\PassOptionsToPackage{table}{xcolor}
\documentclass[10pt,twocolumn,letterpaper]{article}
\usepackage[pagenumbers]{cvpr} %
\renewcommand{\paragraph}[1]{\par\noindent\textbf{#1}\ }

\newcommand{\methodname}{ORDER}

\definecolor{linkblue}{rgb}{0.21,0.49,0.74}
\usepackage[pagebackref,breaklinks,colorlinks,allcolors=linkblue]{hyperref}
\title{The Clock Is the Label:\\Learning Procedural Representations from Instructional Video}

\usepackage{tikz}
\usetikzlibrary{bayesnet}
\usepackage{capt-of}
\usepackage{soul}
\usepackage{minitoc}
\usepackage{pifont}
\usepackage{booktabs} 
\usepackage{graphicx}
\usepackage{colortbl}
\usepackage[accsupp]{axessibility} 
\usepackage{stfloats} %
\usepackage{tabularx}
\usepackage{tocloft}
\usepackage[table]{xcolor}

\author{
    Luigi Seminara$^{1,*}$ \quad
    Hai Nguyen-Truong$^{1,*}$ \quad
    Antonino Furnari$^{2}$ \quad
    Lorenzo Torresani$^{1}$
    \\[0.5em]
    $^{1}$Northeastern University \qquad
    $^{2}$University of Catania
    \\[0.3em]
    {\small \url{https://farsightlab.github.io/ORDER/}}%
}

\begin{document}
\maketitle
\begingroup
\renewcommand{\thefootnote}{\fnsymbol{footnote}}
\footnotetext[1]{Equal contribution.}
\endgroup

\begin{abstract}
Understanding a procedure requires visual representations that distinguish its stages and relate corresponding moments across executions that differ in scene, objects, tools, and pace.
We ask whether relative time within a video provides enough supervision to post-train pretrained visual encoders for procedural understanding, without naming or annotating the steps. Our premise is that different executions of a task follow approximately similar progressions, so normalized temporal position is a noisy but free proxy for which moments correspond.
Building on prior uses of time in timestamp prediction and video alignment, we introduce \methodname{}, which divides each video into temporal bins, samples one window per bin, and uses its relative position as the training target. This construction supports three variants, which classify the temporal bin of each window, predict its position, or rank feature similarities by temporal distance. 
Post-training requires no step vocabulary, step labels, or temporal boundaries. 
All three variants improve zero-shot step and next-step retrieval on EgoPER, CrossTask, and COIN, raising EgoPER step-retrieval mAP from 43.7 to as much as 64.1, while shuffling the targets drops it to 25.9, below the frozen backbone.
Without step names or narrations, \methodname{} comes close to semantic keystep supervision on the same backbone and training videos, on a benchmark designed to evaluate that supervision.
The post-trained features also improve online action segmentation and zero-shot plan selection, and transfer to furniture assembly, a domain absent from training. 
\end{abstract}

\begin{figure*}[t]
\centering
\includegraphics[width=\linewidth]{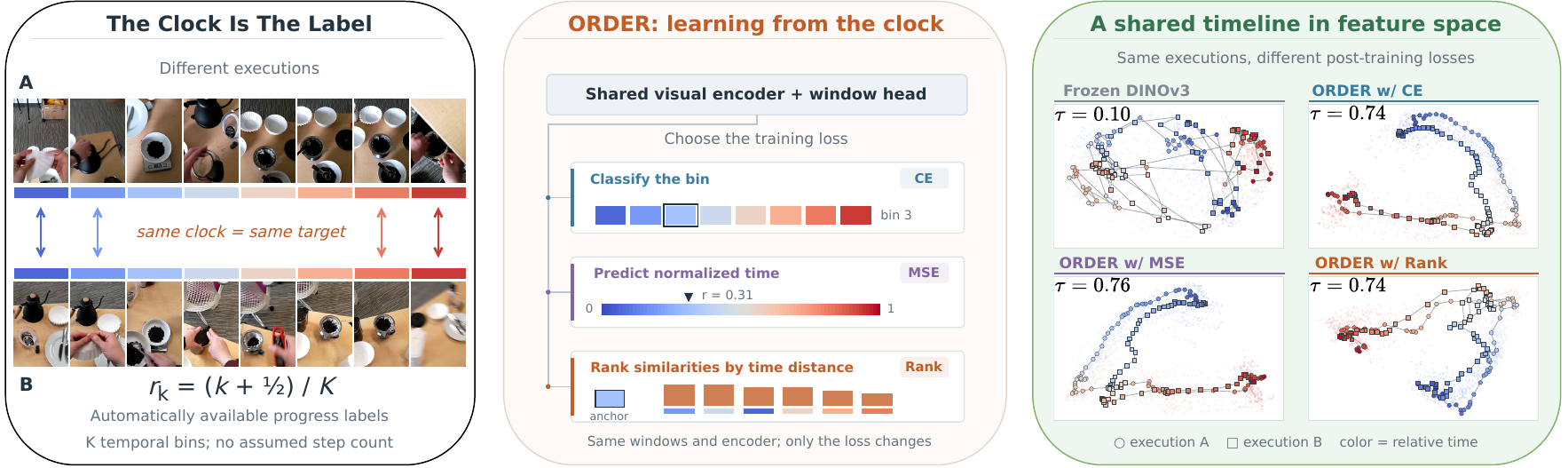}
\caption{\textbf{\methodname{} learns procedural representations using the clock as self-supervision.}
\textbf{Left:} each video is divided into $K$ temporal bins, providing normalized progress targets $r_k=(k+\tfrac{1}{2})/K$ without step annotations (\methodname{}-MSE uses the position of each window instead).
\textbf{Middle:} a shared encoder and window head are post-trained with one of three losses: bin classification (\methodname{}-CE), position prediction (\methodname{}-MSE), or ranking of similarities by temporal distance (\methodname{}-Rank). The three variants differ only in the loss, and only \methodname{}-Rank uses task identities.
\textbf{Right:} PCA visualizations compare frozen DINOv3 features with the learned window representations, whitened using statistics from the HowToCaption training videos.
Circles and squares distinguish two executions, and color indicates relative time.
Kendall's $\tau$
between relative time and the best linear projection of the features (reported on top-left of the PCA visualizations)
rises from 0.10 for frozen DINOv3 to 0.74--0.76 for all three variants of \methodname{}.}
\label{fig:teaser}
\end{figure*}

\section{Introduction}

To assist someone cooking a meal or repairing an appliance, a system must follow where the person is in the procedure. It should recognize the current step, anticipate the next one, help plan toward the goal, and notice when the execution departs from a successful demonstration. These capabilities depend on how an activity unfolds over time, beyond the objects and actions visible at any single moment, and call for visual representations that capture procedural structure.
Such a representation must resolve two complementary challenges. First, it should distinguish meaningful changes in the activity even when the scene and objects remain nearly unchanged. Second, it should relate corresponding stages across executions that look different. Tightening a screw early and late in an assembly, for example, can involve the same hand, tool, and viewpoint, yet move the assembly toward different states. Conversely, different people may perform the same operation with different tools and ingredients, in different scenes, and at different speeds.

In common pretraining objectives, invariance to changes in appearance~\cite{simeoni2025dinov3} does not by itself separate stages that share the same objects and scene. Likewise, predicting masked parts of a video from its visible parts~\cite{assran2025vjepa2,murlabadia2026vjepa2_1} does not specify which moments in different executions should have similar features. As a result, such objectives leave one relationship unconstrained: how feature similarity should reflect progress across demonstrations of the same task.

A common way to supply procedural structure is language supervision. Matching clips to narrations yields transferable action semantics~\cite{miech2020milnce}, but it does not specify how representations should relate as the activity unfolds. Methods that target this structure map narrations onto named steps and use these steps, or the relations between them, to supervise representations (e.g.,~\cite{lin2022distant,zhong2023procedure,zhou2023paprika,ashutosh2023taskgraph}). Such supervision supports recognition and forecasting, but only after semantic targets have been constructed and associated with video. We ask how much of this benefit can instead be obtained from relationships already present in the demonstrations. This leads to our central question: \emph{how much procedural understanding can we learn without naming the steps?}

To answer this question, we build on a familiar source of procedural supervision: the temporal progression of demonstrations. Its value for learning procedural representations has already been shown by relative-time prediction and temporal alignment~\cite{kukleva2019cte,dwibedi2019tcc,haresh2021lav}.
Every window (a contiguous segment of a video) has a relative position in its video, available without assigning an action label or aligning a narration. Independent demonstrations of the same task also follow approximately similar progressions despite differences in scene, objects, tools, and pace. Relative time thus provides a noisy but inexpensive proxy for which moments of different executions correspond. Since it requires no step names, we use it to supervise the structure of visual features directly. We call this signal \emph{the clock}.

Concretely, \methodname{} turns the clock into training targets for pretrained visual encoders. It samples contiguous windows across each video and uses their relative positions as targets (Fig.~\ref{fig:teaser}). Batches combine windows from many demonstrations, so the encoder sees the same targets across changes in appearance and pace. Each window is encoded on its own, without the rest of the video, so its position has to be inferred from what it shows. We study three variants that share this construction, the encoder, and the pooling head: \methodname{}-CE classifies each window into one of $K$ temporal bins, and \methodname{}-MSE predicts its relative position. Both place every window on one scale of progress shared by all tasks and use no task identities. \methodname{}-Rank ranks the similarities between windows of the same task by the distance between their targets, using task identities that come with the video as metadata. The pooling head is discarded after training, so \methodname{} adds no module at inference.

Prior methods learn temporal relationships within individual videos~\cite{chen2022carl,che2026stitch,zhang2025actol,watzenbock2026chronocon} or align pairs of demonstrations, typically from the same task~\cite{dwibedi2019tcc,haresh2021lav}. The shared temporal targets of \methodname{} relate all demonstrations in a batch at once, with no pairwise alignment, which lets us post-train a visual encoder on 46K videos from about 2,000 tasks. The target is noisy for any single window, but because it applies to every window of every video, the noise averages out over many demonstrations.

Our experiments compare the three variants of \methodname{} under the same post-training recipe against frozen features, a control that shuffles the targets within each video, caption supervision, and TaskGraph's keystep supervision~\cite{ashutosh2023taskgraph} on the same videos. We then freeze the post-trained encoders and evaluate them on step and next-step retrieval, online action segmentation and mistake detection, phase recognition in an unseen domain, and zero-shot plan selection. We start from backbones pretrained with image self-supervision (DINOv3~\cite{simeoni2025dinov3}), video self-supervision (V-JEPA 2.1~\cite{murlabadia2026vjepa2_1}), or vision--language learning (InternViT~\cite{zhu2025internvl3}). 

On EgoPER, \methodname{} raises the step-retrieval mAP of frozen DINOv3 from 43.7 to 61.4--64.1 across the three variants. Training with the targets shuffled within each video lowers it to 25.9 (\methodname{}-CE) and 35.8 (\methodname{}-Rank), below the frozen backbone. Without step names or narrations, \methodname{}-Rank comes within 0.64 and 0.35 points of TaskGraph's average on CrossTask and COIN, on its own benchmark.

Our contributions are threefold:
\begin{enumerate}
\item \textbf{Relative time as supervision for post-training.} \methodname{} post-trains visual encoders on the relative position of windows in their video, in three variants that need no step vocabulary, step labels, or alignment.
\item \textbf{Relative time alone improves procedural representations.} Without naming the steps, \methodname{} improves features for step and next-step retrieval and for downstream procedural tasks, with step-retrieval gains on all three backbones. It comes close to keystep supervision on CrossTask and COIN, with no additional inference module.
\item \textbf{The temporal target drives the gains.} Shuffling the targets within each video drops every retrieval metric below the frozen backbone. On DINOv3 the three losses perform similarly on every task. On V-JEPA~2.1 and InternViT, \methodname{}-Rank leads on step retrieval.
\end{enumerate}

\section{Related Work}

\paragraph{Temporal order within one execution.}
Early self-supervised methods learn temporal structure by verifying or sorting frame sequences~\cite{misra2016shuffle,lee2017unsupervised}, identifying inconsistent sequences~\cite{fernando2017self}, or predicting the direction of time~\cite{wei2018learning}. Rank pooling~\cite{fernando2015videodarwin} summarizes the evolution of a video through a function that ranks its frames chronologically. CARL~\cite{chen2022carl} relates feature similarities to temporal distances between frames of augmented views of the same video. PL-Stitch~\cite{che2026stitch} learns chronological frame ordering through Plackett--Luce ranking alongside visual self-supervision. AcTOL~\cite{zhang2025actol} ranks differences in frame--language similarities by temporal distance while encouraging continuity between nearby frames. Time-Contrastive Networks~\cite{sermanet2018tcn} use synchronized camera views, making representations of the same moment similar and those of temporally distant moments dissimilar. These approaches derive temporal supervision from a single execution or from synchronized views of it. \methodname{} instead relates independent demonstrations through their relative time, either on a progress scale shared by all videos (\methodname{}-CE and \methodname{}-MSE) or through comparisons between windows of the same task (\methodname{}-Rank). Finally, temporal direction is distinct from proximity. ArrowRL~\cite{xue2025arrow} trains multimodal models whose answers change when a video is reversed, whereas \methodname{}-Rank constrains similarity as a function of distance in relative time.

\paragraph{Relating executions of the same task.}
Several methods learn temporal correspondences across demonstrations by solving for an explicit alignment between pairs of videos, through cycle consistency~\cite{dwibedi2019tcc,hadji2021gta,donahue2024gtcc}, dynamic time warping~\cite{haresh2021lav}, contrastive alignment~\cite{yang2023tempclr}, or optimal transport~\cite{liu2022vava, ali2025vaot}. Procedure learning methods align videos of a task to discover its key steps and their order~\cite{bansal2022my,chowdhury2024opel,mahmood2026procedure}. Lu and Elhamifar~\cite{lu2022set} learn a consistent ordering of actions across videos from video-level action sets. Continuous Temporal Embedding (CTE)~\cite{kukleva2019cte} takes a different approach, training an MLP on precomputed frame features to predict normalized timestamps across videos of the same activity, then clustering the embeddings for unsupervised action segmentation. VidalMata et al.~\cite{vidalmata2021joint} combine this timestamp regression with a visual embedding learned by next-frame prediction. Unlike CTE, which learns a separate embedding over fixed features and uses $K$ to set the number of action clusters, \methodname{} post-trains the pretrained visual backbone itself, and its $K$ only sets the granularity of the supervision bins. We compare \methodname{}-CE, \methodname{}-MSE and \methodname{}-Rank on the same windows to study how the post-trained features transfer to downstream tasks.

\paragraph{Ranking objectives.}
Learning-to-rank methods such as ListMLE~\cite{xia2008listwise} learn to order predictions with listwise objectives. Rank-N-Contrast~\cite{zha2023rank} extends this idea to representation learning by ranking feature similarities by distances between continuous target values, and \methodname{}-Rank adopts this loss with distances in relative time. ChronoCon~\cite{watzenbock2026chronocon} adapts Rank-N-Contrast to longitudinal scan order, and reports that ranking by elapsed time performs substantially worse in its low-label disease-severity setting, which the authors attribute to the nonlinear relation between elapsed time and progression. Temporal targets for Rank-N-Contrast therefore precede our work. Our contribution is the shared temporal construction and the controlled comparison of losses for post-training, not the loss itself.

\paragraph{Procedural representations.}
Prior work exploits narrations, step descriptions, and procedural structure to learn representations of instructional activities. DistantSup~\cite{lin2022distant} associates video clips with textual step descriptions, and ProcedureVRL~\cite{zhong2023procedure} combines step supervision with masked clip prediction. Paprika~\cite{zhou2023paprika} uses relations from a procedural knowledge graph, and TaskGraph~\cite{ashutosh2023taskgraph} mines a task graph from instructional videos to supervise representations. Other approaches add descriptions of object states and their changes~\cite{zhao2026tss,kung2025statechange}, or learn task graphs from keystep sequences for online mistake detection~\cite{seminara2024differentiable}. Other models learn temporal context over clip features, through masked step modeling~\cite{narasimhan2023videotaskformer}, step discovery~\cite{dvornik2023stepformer,shah2023steps}, hierarchical activity representations~\cite{peirone2025hiero}, or, in the concurrent P-JEPA~\cite{tristram2026p}, prediction of masked action-level embeddings from frozen visual features. \methodname{} differs from the language-supervised methods in using relative window position as its target, and from the context models in training the visual backbone itself. Our comparison with TaskGraph examines the first difference on the same backbone and data.

\paragraph{Pretrained visual representations.}
Our experiments span three pretraining paradigms, vision-language pretraining~\cite{miech2020milnce,NEURIPS2022_31fb284a,pramanick2023egovlpv2}, visual self-supervision~\cite{simeoni2025dinov3,he2022masked}, and JEPA-style video prediction~\cite{assran2025vjepa2,murlabadia2026vjepa2_1}. These objectives do not explicitly require feature similarities across demonstrations of a task to reflect relative position in the procedure, which is the relationship \methodname{} supervises.

\section{Method}
\label{sec:method}
\begin{figure}
    \centering
    \includegraphics[width=\linewidth]{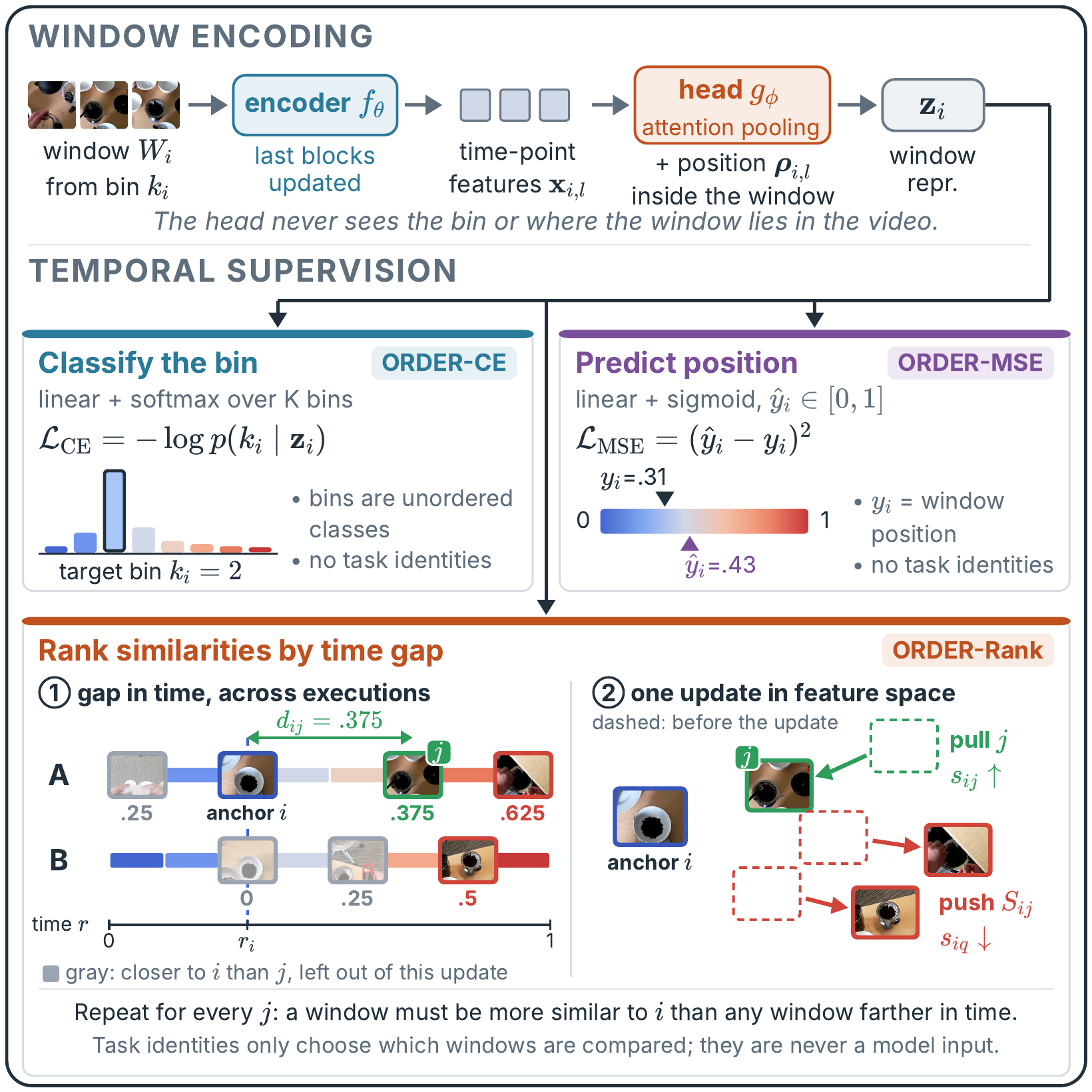}
        \caption{{Overview of \methodname{}. Windows sampled from temporal bins are encoded by $f_\theta$ and pooled by an attention head $g_\phi$ into $\mathbf{z}_i$, which is supervised by one of three objectives: classifying the bin (CE), predicting the window position (MSE), or ranking similarities by time gap (Rank).}}
    \label{fig:method}
\end{figure}
\subsection{Problem Formulation}
Let $\mathcal{D}=\{V_n\}_{n=1}^{N}$ be a collection of $N$ instructional videos, where $V_n$ is the $n$-th video and $T_n$ its duration.
Given a pretrained visual encoder $f_{\theta_0}$, our goal is to post-train it into an encoder $f_\theta$ whose features better support procedural understanding.
Training requires no annotated steps, temporal boundaries, or predefined step vocabulary.
We build on the assumption that independent demonstrations of the same task often follow a similar progression, despite differences in scene, objects, tools, and pace.
We therefore use normalized temporal position as an approximate indicator of procedural progress, which lets us supervise the encoder without aligning the demonstrations.

\subsection{\methodname{}}
We introduce \methodname{} (Fig.~\ref{fig:teaser}), a framework that post-trains pretrained visual encoders using temporal supervision from instructional videos. 
The framework consists of three stages:
\textbf{1) Temporal Construction}, which partitions videos into temporal bins and samples one window per bin, each with its relative position in the video;
\textbf{2) Window Encoding}, which extracts and aggregates visual features into a representation for each window; and
\textbf{3) Temporal Supervision}, which trains the encoder through bin classification, position prediction, or similarity ranking.
All three variants share the same sampling procedure and architecture. We call them \methodname{}-CE, which classifies the bin of each window, \methodname{}-MSE, which predicts its position, and \methodname{}-Rank, which ranks window similarities by temporal distance. Only \methodname{}-Rank uses task identities, which come with the videos as metadata~\cite{miech2019howto100m}, to compare windows of the same task. \methodname{}-CE and \methodname{}-MSE never use them, since they place every window on one scale of progress common to all tasks.

\subsubsection{Temporal Construction}
We divide each video $V_n$ of duration $T_n$ into $K$ equal temporal bins, indexed by $k\in\{0,\ldots,K-1\}$ (Fig.~\ref{fig:teaser}, left). To vary the content observed during training, from each bin we sample a window $W_{n,k}=[a_{n,k},a_{n,k}+\ell_{n,k})$ of random length and position, covering between half and all of the bin. The bins define this sampling for all three variants. For \methodname{}-CE and \methodname{}-Rank, they also define the temporal target of each window, the relative position of its bin center:
\begin{equation}
    r_{n,k}=\frac{k+\tfrac{1}{2}}{K}\in(0,1).
    \label{eq:order_progress}
\end{equation}
\methodname{}-MSE uses the position of the window itself, as described below.
Windows from the same bin of different videos share a target, even though they may not show the same action. $K$ sets the granularity of this supervision, not the number of procedural steps.

Each batch contains several tasks and several demonstrations per task, with one window sampled from each bin. We index the windows of a batch by $i$, and write $W_i$, $r_i$ and $n(i)$ for the window, its target and its source video.

\subsubsection{Window Encoding}

The visual encoder (Fig.~\ref{fig:method}, top) $f_\theta$ produces one feature per time point, sampled once per second. The objectives are defined on windows, which span tens of seconds (25--50\,s at $K=8$). For each window $W_i=[a_i,a_i+\ell_i)$, we sample up to $L_{\max}$ evenly spaced time points $t_{i,1},\ldots,t_{i,L_i}$ and extract a feature $\mathbf{x}_{i,l}\in\mathbb{R}^{d}$ for each of them. Image encoders~\cite{simeoni2025dinov3,zhu2025internvl3} average the features of the frames within each time point, and video encoders~\cite{murlabadia2026vjepa2_1} use features of short tubelets.

A pooling head $g_\phi$ maps the features of a window to a single representation $\mathbf{z}_i$, on which the objectives are computed. It standardizes each feature with fixed per-channel statistics of the pretrained encoder, adds a learned embedding of its position in the window ($\boldsymbol{\rho}_{i,l}$), and aggregates the features by attention pooling with four learned queries. The position embeddings let the head weight the time points by where they occur in the window, for instance favoring the most recent ones. They describe only the position \emph{inside the window}, never the position of the window in the video. Each window is encoded on its own, without the rest of the video, so the encoder must infer where a window falls in the procedure from its visual content.

\subsubsection{Temporal Supervision}
The three variants of \methodname{} (Fig.~\ref{fig:method}, bottom) share the sampling of windows and their encoding according to the mechanism outlined above. They differ only in the loss applied to the window representations $\mathbf{z}_i$ of a batch. \methodname{}-CE and \methodname{}-MSE predict a temporal target from each window individually, on one scale of progress common to all tasks, and never use task identities. \methodname{}-Rank compares windows of the same task and uses task identities to select them.

\paragraph{Bin Classification (CE).}
The classification variant predicts the temporal bin containing each sampled window.
A linear classifier maps the window representation $\mathbf{z}_i$ to a probability distribution over $K$ bins using a softmax activation.
We optimize the classifier with cross-entropy loss, using the window's bin index $k_i$ as the target.
The same temporal classes are shared across all videos and tasks, representing relative positions in the procedure rather than annotated steps.

\paragraph{Position Prediction (MSE).}
The position prediction variant maps the window representation $\mathbf{z}_i$ to a scalar in $[0,1]$ with a linear layer followed by a sigmoid, and is trained with a mean squared error. Following CTE~\cite{kukleva2019cte}, the target is the mean of the time points sampled from the window, normalized by the duration of the source video.

\paragraph{Temporal Similarity Ranking (Rank).}
Ranking supervises the similarities between window representations directly.
We encourage windows closer in normalized time to have more similar features than those farther apart.
We treat each window $i$ of a batch in turn as an \emph{anchor} and compare it with the other windows of the same task, from its own video and from different executions. Let $c_n$ be the task of video $V_n$, given by its metadata. Task identities only select which windows are compared, and are never an input of the model. The windows compared with anchor $i$ are $\mathcal{G}_i=\{j\ne i:c_{n(j)}=c_{n(i)}\}$. For $j\in\mathcal{G}_i$, we denote their distance in normalized time by $d_{ij}=|r_i-r_j|$, and the cosine similarity between $\mathbf{z}_{i}$ and $\mathbf{z}_{j}$ of their window representations by $s_{ij}$.

For each pair $(i,j)$, we define $\mathcal{S}_{ij}=\{q\in\mathcal{G}_i:d_{iq}\ge d_{ij}\}$, containing windows at least as far from the anchor as $j$.
We minimize the objective:
\begin{equation}
    \mathcal{L}_{\mathrm{Rank}}=
    -\frac{1}{|\mathcal{P}|}\sum_{(i,j)\in\mathcal{P}}
    \log\frac{\exp(s_{ij}/\psi)}
    {\sum_{q\in\mathcal{S}_{ij}}\exp(s_{iq}/\psi)},
    \label{eq:order_rank}
\end{equation}
where $\mathcal{P}=\{(i,j):j\in\mathcal{G}_i\}$ and $\psi$ is a temperature parameter.
Windows at equal temporal distances are treated as ties, without imposing an arbitrary order between them.
For each anchor, this loss is the ListMLE loss~\cite{xia2008listwise} applied to the similarities $s_{ij}$, with windows ordered by their temporal distance and ties kept in the denominator. Rank-N-Contrast~\cite{zha2023rank} introduced this use of the loss for representation learning on regression tasks. We change it in two ways. Comparisons are restricted to windows of the same task, and similarity is the cosine instead of the negative $\ell_2$ distance. The loss itself is not a contribution of this work.
The same objective supervises relationships within and across demonstrations, without requiring explicit temporal alignment.

\paragraph{Differences between the objectives.}
The ranking loss depends only on the distances $d_{ij}$, so it is symmetric in time. A window $0.2$ before the anchor and one $0.2$ after it are treated alike. Bin classification and position prediction instead predict the absolute position of each window, which determines whether one window precedes another. Bin classification treats the bins as unordered classes, so a prediction in a neighboring bin is penalized as much as one in a distant bin. These two objectives also never use task identities. Their prediction layer is shared by all tasks, so every window of every demonstration is mapped onto one common scale of progress, and demonstrations are related through this scale without any comparison between windows. The ranking loss relates demonstrations only through direct comparisons between windows of the same task.

\subsection{Post-Training and Transfer}
\label{sec:supp_post_training}
Within each backbone, the three variants use the same sampling procedure and optimizer settings. We update the last encoder blocks (see supplement) and the pooling head $g_\phi$. 
For \methodname{}-CE and \methodname{}-MSE, we also update the corresponding prediction layer. The main evaluations use the post-trained encoder features and discard $g_\phi$.

\section{Experiments and Results}
\label{sec:experiments}

We address three questions. Does supervision from relative time improve pretrained visual features across backbones, and which part of the supervision is responsible (Sec.~\ref{sec:experiment_temporal_controls})? Do the improved features help on procedural tasks they were not trained for (Sec.~\ref{sec:experiment_backbone_transfer})? How close does time alone come to supervision from semantic keystep labels, on the same backbone and training videos (Sec.~\ref{sec:experiment_taskgraph})?

\subsection{Experimental Setup}
\label{sec:experiment_setup}

\paragraph{Training.}
We post-train three backbones (DINOv3 ViT-L/16~\cite{simeoni2025dinov3}, V-JEPA~2.1 ViT-L~\cite{murlabadia2026vjepa2_1}, and InternViT-300M~\cite{zhu2025internvl3}), pretrained with image self-supervision, video self-supervision, and vision-language learning, respectively. We present our main results with DINOv3 (see the supplement for other results). Its frozen features are the strongest of the three (Fig.~\ref{fig:exp_backbones}), so gains are measured against the strongest starting point. For a matched comparison, we retrain the supervised baselines (ProTAS~\cite{shen2024progress} and VAOT~\cite{ali2025vaot}\footnote{We fine-tuned the complete backbone of DINOv3 end-to-end as in~\cite{ali2025vaot}.}) on DINOv3 features, so that they and \methodname{} start from the same encoder. Unless noted otherwise, we post-train on 46,408 HowToCaption videos~\cite{shvetsova2024howtocaption} spanning 1,996 HowTo100M tasks~\cite{miech2019howto100m}. We remove all COIN and CrossTask videos from the training set and hold out 900 further videos as a validation set for early stopping, so no test dataset is used to select checkpoints. We use $K=8$ bins by default. ORDER-CE, ORDER-MSE, and ORDER-Rank (CE, MSE, and Rank for short) share all settings and differ only in the loss (Sec.~\ref{sec:method}). Only the Rank loss uses task identities, to select which windows are compared. None of the three variants uses captions or step annotations.

\paragraph{Evaluation.}
We compare the frozen and the post-trained backbone under identical downstream protocols, using only the backbone features: the window head and all training-time prediction layers are discarded. For DINOv3, we encode eight frames per second and average their CLS tokens into one feature per second, which dense tasks use as their time points. Online tasks instead decide at every encoded frame, from the mean feature over the past $H$ seconds (its \emph{causal history}), so they never use future frames; as in ESTANet~\cite{lee2026estanet}, decisions are smoothed by a causal 3-s mode filter. The evaluations differ in how much is trained on top of the features: nothing for step retrieval, next-step retrieval, and WorldPrediction~\cite{chen2025worldprediction}; a memory of training videos for online action segmentation and online mistake detection; a linear SVM for IKEA-ASM~\cite{benshabat2021ikea} phase classification~\cite{ali2025vaot}, whose retrieval metric (AP@$K$) is training-free; and trained heads for the recognition and forecasting benchmark~\cite{ashutosh2023taskgraph}. We define each task and its protocol with its results.

\subsection{Analysis of the Temporal Supervision}
\label{sec:experiment_temporal_controls}

\begin{table*}[tbp]
\centering
\caption{\textbf{Step and next-step retrieval with different temporal losses.} Next: next-step accuracy from a 16-s causal history. ORDER rows: mean over three post-training seeds. Frozen and shuffled-target rows: single runs. $\pm$: half-width of the 95\% bootstrap interval over test videos and seeds (test videos only for single runs). Bold: highest score per column.}
\label{tab:exp_losses}
\label{tab:exp_retrieval}
\footnotesize
\setlength{\tabcolsep}{4pt}
\renewcommand{\arraystretch}{1.12}
\begingroup
\setbox0=\hbox{%
\begin{tabular}{lrrrrrrrrr}
\toprule
 & \multicolumn{3}{c}{EgoPER} & \multicolumn{3}{c}{CrossTask} & \multicolumn{3}{c}{COIN} \\
\cmidrule(lr){2-4}\cmidrule(lr){5-7}\cmidrule(lr){8-10}
Encoder & mAP & R@1 & Next & mAP & R@1 & Next & mAP & R@1 & Next \\
\midrule
DINOv3 (frozen) & $43.7{\scriptstyle\,\pm\,0.8}$ & $69.4{\scriptstyle\,\pm\,2.1}$ & $36.4{\scriptstyle\,\pm\,2.1}$ & $37.9{\scriptstyle\,\pm\,0.7}$ & $53.9{\scriptstyle\,\pm\,1.7}$ & $28.0{\scriptstyle\,\pm\,1.9}$ & $49.1{\scriptstyle\,\pm\,0.4}$ & $56.7{\scriptstyle\,\pm\,1.0}$ & $44.3{\scriptstyle\,\pm\,1.5}$ \\
\midrule
ORDER-CE & $\mathbf{64.1}{\scriptstyle\,\pm\,2.0}$ & $\mathbf{86.0}{\scriptstyle\,\pm\,1.8}$ & $\mathbf{44.7}{\scriptstyle\,\pm\,2.1}$ & $43.1{\scriptstyle\,\pm\,0.7}$ & $\mathbf{61.9}{\scriptstyle\,\pm\,1.7}$ & $30.7{\scriptstyle\,\pm\,1.8}$ & $52.9{\scriptstyle\,\pm\,0.4}$ & $61.8{\scriptstyle\,\pm\,1.1}$ & $45.9{\scriptstyle\,\pm\,1.5}$ \\
ORDER-MSE & $61.4{\scriptstyle\,\pm\,1.2}$ & $84.4{\scriptstyle\,\pm\,1.4}$ & $43.3{\scriptstyle\,\pm\,2.2}$ & $42.9{\scriptstyle\,\pm\,0.8}$ & $60.7{\scriptstyle\,\pm\,1.9}$ & $\mathbf{31.0}{\scriptstyle\,\pm\,2.0}$ & $52.6{\scriptstyle\,\pm\,0.5}$ & $61.5{\scriptstyle\,\pm\,1.1}$ & $\mathbf{46.3}{\scriptstyle\,\pm\,1.4}$ \\
ORDER-Rank & $62.7{\scriptstyle\,\pm\,1.6}$ & $85.1{\scriptstyle\,\pm\,1.5}$ & $43.7{\scriptstyle\,\pm\,2.0}$ & $\mathbf{43.6}{\scriptstyle\,\pm\,0.7}$ & $61.3{\scriptstyle\,\pm\,1.7}$ & $30.6{\scriptstyle\,\pm\,1.8}$ & $\mathbf{53.1}{\scriptstyle\,\pm\,0.5}$ & $\mathbf{62.1}{\scriptstyle\,\pm\,1.0}$ & $\mathbf{46.3}{\scriptstyle\,\pm\,1.4}$ \\
\midrule
ORDER-CE (shuffled targets) & $25.9{\scriptstyle\,\pm\,0.5}$ & $52.6{\scriptstyle\,\pm\,2.4}$ & $27.9{\scriptstyle\,\pm\,2.1}$ & $28.1{\scriptstyle\,\pm\,0.5}$ & $40.5{\scriptstyle\,\pm\,1.6}$ & $23.9{\scriptstyle\,\pm\,1.8}$ & $40.9{\scriptstyle\,\pm\,0.3}$ & $44.0{\scriptstyle\,\pm\,1.0}$ & $37.7{\scriptstyle\,\pm\,1.5}$ \\
ORDER-Rank (shuffled targets) & $35.8{\scriptstyle\,\pm\,0.8}$ & $63.9{\scriptstyle\,\pm\,1.9}$ & $32.1{\scriptstyle\,\pm\,2.0}$ & $31.0{\scriptstyle\,\pm\,0.5}$ & $46.2{\scriptstyle\,\pm\,1.7}$ & $25.8{\scriptstyle\,\pm\,1.8}$ & $43.4{\scriptstyle\,\pm\,0.4}$ & $48.6{\scriptstyle\,\pm\,1.1}$ & $39.9{\scriptstyle\,\pm\,1.4}$ \\
\bottomrule
\end{tabular}}%
\ifdim\wd0>\linewidth
    \resizebox{\linewidth}{!}{\box0}%
\else
    \makebox[\linewidth][c]{\box0}%
\fi
\endgroup
\end{table*}

\paragraph{Step and next-step retrieval.}
Step retrieval uses each annotated step segment of a test video, represented by its mean feature, as a query against the segments of other videos of the same task, ranked by cosine similarity (mAP and R@1, correct when the step matches). Next-step retrieval matches a 16-s causal history to the most similar moment in other videos and predicts the next distinct step after it (accuracy). On EgoPER~\cite{lee2024error}, mAP increases from 43.7 with frozen features to 61.4--64.1 with the three variants (Tab.~\ref{tab:exp_losses}). The gains extend to CrossTask~\cite{zhukov2019cross} and COIN~\cite{tang2019coin}. CE has the highest mean on all three EgoPER retrieval measures, and Rank has the highest mAP on CrossTask and COIN. Elsewhere on these two datasets, the three variants are within about one point of each other.

\begin{figure}[t]
\centering
\includegraphics[width=\linewidth]{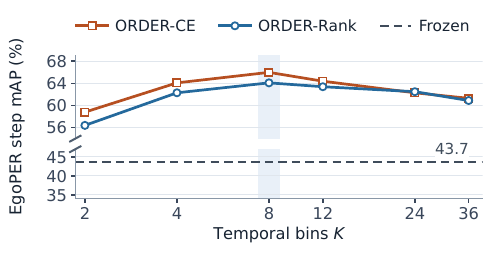}
\caption{\textbf{Temporal supervision granularity on EgoPER.} Step retrieval mAP of CE and Rank for different numbers of bins $K$ (single seed). Horizontal line shows frozen DINOv3.}
\label{fig:exp_granularity}
\end{figure}

\paragraph{Shuffled targets.}
To test whether the encoder learns from the temporal order of each video, we train CE and Rank at $K=8$ with the targets shuffled within each video. Each window then receives the target of another window from the same video, so the windows, the loss, and the targets of each video stay the same and only their order is lost. EgoPER step mAP falls from 64.1 to 25.9 for CE and from 62.7 to 35.8 for Rank, and every retrieval metric on the three datasets drops below frozen DINOv3 (Tab.~\ref{tab:exp_losses}).

\paragraph{Granularity.}
To test how finely the clock should be read, we vary the number of bins $K$ for CE and Rank (Fig.~\ref{fig:exp_granularity}). EgoPER step retrieval peaks at $K=8$ for both losses and degrades faster with coarser bins than with finer ones.

\begin{figure}[t]
\centering
\includegraphics[width=\linewidth]{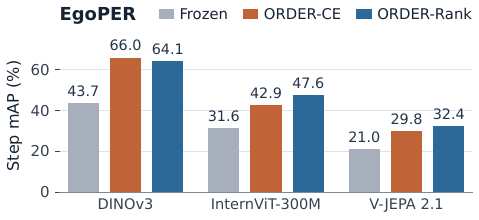}
\caption{\textbf{Step retrieval across backbones.} On EgoPER, both ORDER-CE and ORDER-Rank improve step retrieval mAP over all the corresponding frozen backbones. All post-training runs use $K=8$ (single seed).}
\label{fig:exp_backbones}
\end{figure}

\paragraph{Generalization across backbones.}
To test whether the gains depend on DINOv3, we post-train V-JEPA~2.1~\cite{murlabadia2026vjepa2_1} and InternViT-300M~\cite{zhu2025internvl3} with the same recipe and data ($K=8$) and evaluate step retrieval on EgoPER (Fig.~\ref{fig:exp_backbones}) and on CrossTask and COIN (supplement). Both CE and Rank improve every backbone on every dataset, so the effect is not specific to DINOv3. The better loss, however, depends on the backbone: on DINOv3 the two are close (66.0 and 64.1 EgoPER mAP for a single seed), while on InternViT-300M and V-JEPA~2.1 Rank leads (47.6 vs.\ 42.9 and 32.4 vs.\ 29.8 for a single seed).

\begin{figure*}[t]
\centering
\includegraphics[width=\textwidth]{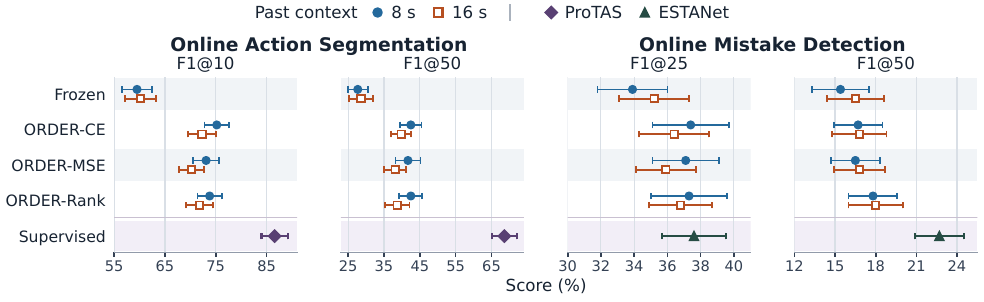}
\caption{\textbf{Online transfer on EgoPER.} Memory readouts with causal histories of 8 or 16\,s; every method decides at every frame and is smoothed by the causal mode filter of ESTANet~\cite{lee2026estanet}. Supervised references are trained on EgoPER labels with frame-level frozen DINOv3 features (ProTAS~\cite{shen2024progress} for segmentation, ESTANet~\cite{lee2026estanet} for mistakes). Error bars are 95\% bootstrap intervals over test videos and the three seeds (test videos only for frozen DINOv3). Plot scales differ by panel.}
\label{fig:exp_online_transfer}
\end{figure*}

\paragraph{Comparison with caption supervision.}
HowToCaption~\cite{shvetsova2024howtocaption} pairs each video with captions aligned to clips, which lets us test two choices of our construction against caption supervision (Tab.~\ref{tab:exp_caption}). The first is how windows are defined: by uniform bins, or by the caption clips, which follow the narrated actions. The second is the target distance by which \methodname{}-Rank ranks pairs: the temporal distance $d_{ij}=|r_i-r_j|$, with $r$ the clip midpoint for caption clips; the caption distance, one minus the cosine similarity of the MiniLM caption embeddings~\cite{wang2020minilm}, where a uniform window takes the overlap-weighted mean of the captions it contains; or their sum $d_{ij}+\lambda(1-\cos)$, with $\lambda=5$. Every entry is a single training run with the same seed. As a reference for run-to-run variation, the uniform setting with the temporal distance spans 61.0--64.1 mAP across three training seeds. 
Tab.~\ref{tab:exp_caption} shows that the choice of windows matters more than the choice of distance: for every distance, uniform windows beat caption clips, by 8.0, 4.4, and 5.8 mAP.
Window length does not explain this gap, since uniform windows cut to 8\,s still reach 64.3 mAP,
against 64.1 at full length. The main remaining difference is coverage: caption clips cover only the narrated part of each video (about 30\% of its seconds), while uniform windows tile the whole video in temporal order. The distance has a smaller but complementary effect: on uniform windows, adding the caption distance to the temporal one gives the best result in the table, 66.1 mAP (+2.0).

\subsection{Downstream Procedural Tasks}
\label{sec:experiment_backbone_transfer}

\begin{table}[t]
\centering
\footnotesize
\setlength{\tabcolsep}{6pt}
\caption{\textbf{Windows and target distance on EgoPER.} Step retrieval mAP of \methodname{}-Rank (single seed) for the window and distance choices described in the text.}
\label{tab:exp_caption}
\begin{tabular}{lccc}
\toprule
& \multicolumn{3}{c}{Target distance} \\
\cmidrule(l){2-4}
Windows & Temporal & Caption & Both \\
\midrule
Caption clips (8\,s) & 56.1 & 60.8 & 60.3 \\
Uniform, $K=8$ (25--50\,s) & 64.1 ${\scriptstyle{(+8.0)}}$ & 65.2 ${\scriptstyle{(+4.4)}}$ & 66.1 ${\scriptstyle{(+5.8)}}$ \\
\bottomrule
\end{tabular}
\end{table}

\begin{table*}[t]
\centering
\caption{\textbf{Downstream procedural tasks with DINOv3.} \textit{Left}: WorldPrediction~\cite{chen2025worldprediction} zero-shot accuracy on world modeling (WM) and procedural planning (PP). \textit{Middle}: IKEA-ASM~\cite{benshabat2021ikea} phase recognition~\cite{ali2025vaot}, with linear SVM accuracy (Acc.) using 10\%, 50\%, or 100\% of the labeled training videos and label-free retrieval (AP@10). ORDER rows: mean over three post-training seeds. \textit{Right}: recognition and forecasting benchmark~\cite{ashutosh2023taskgraph}, averaged over keystep recognition, task recognition, and keystep forecasting (mean $\pm$ std over three head seeds). TaskGraph objective: the loss of~\cite{ashutosh2023taskgraph} applied to DINOv3 on our training corpus. Bold: best per column among encoders that never see the evaluation dataset.}
\label{tab:exp_ikea_main}
\label{tab:exp_worldprediction}
\label{tab:exp_taskgraph}
\label{tab:downstream}
\footnotesize
\setlength{\tabcolsep}{3pt}
\begin{tabular}[t]{@{}lrr@{}}
\toprule
\multicolumn{3}{@{}l}{\textbf{WorldPrediction}} \\
Method & WM & PP \\
\midrule
Qwen2.5-VL (72B) & 57.0 & 36.7 \\
Claude 3.5 Sonnet & 53.3 & 38.1 \\
\midrule
DINOv3 (frozen) & 57.1 & 35.6 \\
ORDER-CE & \textbf{63.6} & \textbf{40.2} \\
ORDER-MSE & 61.3 & 38.6 \\
ORDER-Rank & \textbf{63.6} & 39.9 \\
\bottomrule
\end{tabular}\hspace{1.2em}%
\begin{tabular}[t]{@{}lrrrr@{}}
\toprule
\multicolumn{5}{@{}l}{\textbf{IKEA-ASM}} \\
Method & Acc.\,10\% & 50\% & 100\% & AP@10 \\
\midrule
VAOT (ResNet-50) & $33.7$ & $36.4$ & $38.6$ & $31.9$ \\
VAOT (DINOv3) & $34.1$ & $41.1$ & $40.7$ & $34.2$ \\
\midrule
DINOv3 (frozen) & $22.9$ & $30.5$ & $27.0$ & $24.9$ \\
ORDER-CE   & $29.3$ & $38.1$ & $\mathbf{38.6}$ & $29.1$ \\
ORDER-MSE  & $28.6$ & $\mathbf{39.2}$ & $38.2$ & $28.5$ \\
ORDER-Rank & $\mathbf{30.2}$ & $38.5$ & $38.3$ & $\mathbf{29.3}$ \\
\bottomrule
\end{tabular}\hspace{1.2em}%
\begin{tabular}[t]{@{}lrr@{}}
\toprule
\multicolumn{3}{@{}l}{\textbf{Recognition and Forecasting}} \\
DINOv3 backbone & CrossTask & COIN \\
\midrule
TaskGraph objective & $\mathbf{61.63}{\scriptstyle\,\pm\,0.16}$ & $62.09{\scriptstyle\,\pm\,0.14}$ \\
ORDER-Rank+captions & $61.35{\scriptstyle\,\pm\,0.11}$ & $\mathbf{62.26}{\scriptstyle\,\pm\,0.08}$ \\
\midrule
DINOv3 (frozen) & $57.53{\scriptstyle\,\pm\,0.25}$ & $59.21{\scriptstyle\,\pm\,0.02}$ \\
ORDER-CE & $60.56{\scriptstyle\,\pm\,0.25}$ & $61.62{\scriptstyle\,\pm\,0.15}$ \\
ORDER-MSE & $60.13{\scriptstyle\,\pm\,0.19}$ & $61.10{\scriptstyle\,\pm\,0.10}$ \\
ORDER-Rank & $60.99{\scriptstyle\,\pm\,0.10}$ & $61.74{\scriptstyle\,\pm\,0.13}$ \\
\bottomrule
\end{tabular}
\end{table*}

\paragraph{Plan selection on WorldPrediction.}
WorldPrediction~\cite{chen2025worldprediction} asks models to select, among candidates, the action (world modeling, WM) or the action sequence (procedural planning, PP) that connects given start and goal states. We score each candidate by the mean squared error between its features at its start and end and those of the given start and goal states, without training a readout. On the same evaluation examples as the published methods, all three variants improve over frozen DINOv3 on both tasks (Tab.~\ref{tab:exp_worldprediction}). CE and Rank tie at 63.6 on WM, up from 57.1, and CE raises PP accuracy from 35.6 to 40.2. These scores exceed the strongest published references in the table by 6.6 and 2.1 points, respectively.

\paragraph{Online action segmentation.}
We label each frame by pooling standardized backbone features over the
preceding $H$ seconds and taking a similarity-weighted vote among the
ten nearest labeled training windows from the same task, without
training a segmentation model.
All three \methodname{} variants improve over frozen DINOv3 on F1@10
and F1@50 at both history lengths (Fig.~\ref{fig:exp_online_transfer}, left).
With an 8-s history, \methodname{}-CE raises F1@10 from 59.5 to 75.2 and
F1@50 from 27.7 to 42.5.
ProTAS~\cite{shen2024progress}, trained on EgoPER step labels using frozen
DINOv3 features, remains ahead on both metrics.
See the supplementary material for details.

\paragraph{Online mistake detection.}
We flag a test frame when its recent visual history differs from
those in correct training videos. We pool $\ell_2$-normalized backbone
features over the preceding $H$ seconds and threshold the mean cosine
distance to the ten nearest training windows. The threshold is
calibrated on correct training videos, without fitting a detector or
using frame-wise labels. With an 8-s history, \methodname{}-Rank raises
F1@25 from 33.9 for frozen DINOv3 to 37.3, close to the 37.6 achieved by
ESTANet~\cite{lee2026estanet} trained on frame-wise action labels with
the same frozen backbone (Fig.~\ref{fig:exp_online_transfer}, right).
ESTANet retains a lead at the stricter F1@50 threshold (22.7 vs.\ 17.8).
See the supplementary material for details.

\paragraph{Phase recognition on IKEA-ASM.}
IKEA-ASM~\cite{benshabat2021ikea} tests transfer to furniture assembly, a domain absent from our training corpus. Following VAOT~\cite{ali2025vaot}, a linear SVM trained on the time points of 10\%, 50\%, or 100\% of the labeled training videos predicts the assembly phase of each test time point, and AP@10 measures label-free retrieval of the same phase across test videos. With all training videos, Rank raises phase accuracy from 27.0 to 38.3 and AP@10 from 24.9 to 29.3 (Tab.~\ref{tab:exp_ikea_main}). VAOT trains the same DINOv3 backbone on the IKEA-ASM training videos and reaches 40.7 and 34.2. Without seeing any IKEA-ASM video, Rank recovers 82\% of VAOT's accuracy gain over the frozen backbone and about half of its retrieval gain.

\subsection{Comparison with Semantic Keystep Supervision}
\label{sec:experiment_taskgraph}
TaskGraph~\cite{ashutosh2023taskgraph} post-trains the encoder with semantic pseudo-labels, assigning each clip the wikiHow keystep that best matches its narration. We train it from the same pretrained DINOv3 backbone on the same training corpus as ORDER, using the clips eligible for its pseudo-labels, so the main difference is the supervision (keystep semantics versus position in time).
All three variants improve all twelve metrics over frozen DINOv3 (Tab.~\ref{tab:exp_taskgraph}). With time as its only signal, Rank comes within 0.64 points of TaskGraph's average on CrossTask and 0.35 on COIN. The gap lies in CrossTask keystep recognition, the task closest to TaskGraph's labels (59.6 vs.\ 58.6 with the MLP head, 66.3 vs.\ 64.3 with the Transformer). On keystep forecasting, Rank is within 0.4 points of TaskGraph in every setting. Adding caption distances narrows the gap on CrossTask to 0.28 and puts Rank above TaskGraph on COIN (62.26 vs.\ 62.09).

\section{Conclusion}
\label{sec:conclusion}
We asked how much procedural understanding can be learned without naming the steps. Using the relative position of windows as the target, \methodname{} post-trains pretrained backbones without keystep labels, captions, or task graphs. All three variants (\methodname{}-CE, -MSE, and -Rank) improve step and next-step retrieval on EgoPER, CrossTask, and COIN, and the gains carry over to online action segmentation, assembly phase recognition, and plan selection. Shuffling the targets within each video drops every retrieval metric below frozen DINOv3, so the gains depend on the link between windows and their temporal position. Without step names, \methodname{}-Rank comes within 0.64 and 0.35 points of TaskGraph on the CrossTask and COIN averages. No single objective leads everywhere. The clock remains a noisy signal. It improves the features without telling which moments correspond across demonstrations.

\section*{Acknowledgments}
This work was funded in part by Northeastern University startup funds and the President Joseph E. Aoun Chair. Experiments were run on Northeastern University's Explorer cluster and on the Massachusetts Green High Performance Computing Center (MGHPCC) AI Computing Resource (AICR), established through the Massachusetts AI Hub. We thank Northeastern's Research Computing team for their support.

{\small\bibliographystyle{ieeenat_fullname}\bibliography{main}}

\doparttoc
\faketableofcontents

\clearpage
\maketitlesupplementary

\setcounter{secnumdepth}{-2}
\part{}
\setcounter{secnumdepth}{2}

\appendix
\renewcommand{\thesubsection}{\thesection.\arabic{subsection}}

\begingroup
  \cftsetindents{section}{0em}{1.5em}
  \cftsetindents{subsection}{0.5em}{2.4em}
  \renewcommand{\cftsecaftersnum}{}
  \renewcommand{\cftsecaftersnumb}{}
  \renewcommand{\cftsubsecaftersnum}{}
  \renewcommand{\cftsubsecaftersnumb}{}
  \parttoc
\endgroup

\section{Method}
\label{appendix:method}
This section complements Sec.~\ref{sec:method} with the implementation details of the post-training; the notation follows the main paper.
The training setup is identical across the three variants of \methodname{} and across the three visual backbones, differing only in architectural parameters specific to each encoder: input resolution, frames per time point, and the token summarizing each time point.
\Cref{tab:supp_recipe} lists these configurations together with all the shared hyperparameters.

\begin{figure*}[t]
  \centering
  \includegraphics[width=\linewidth]{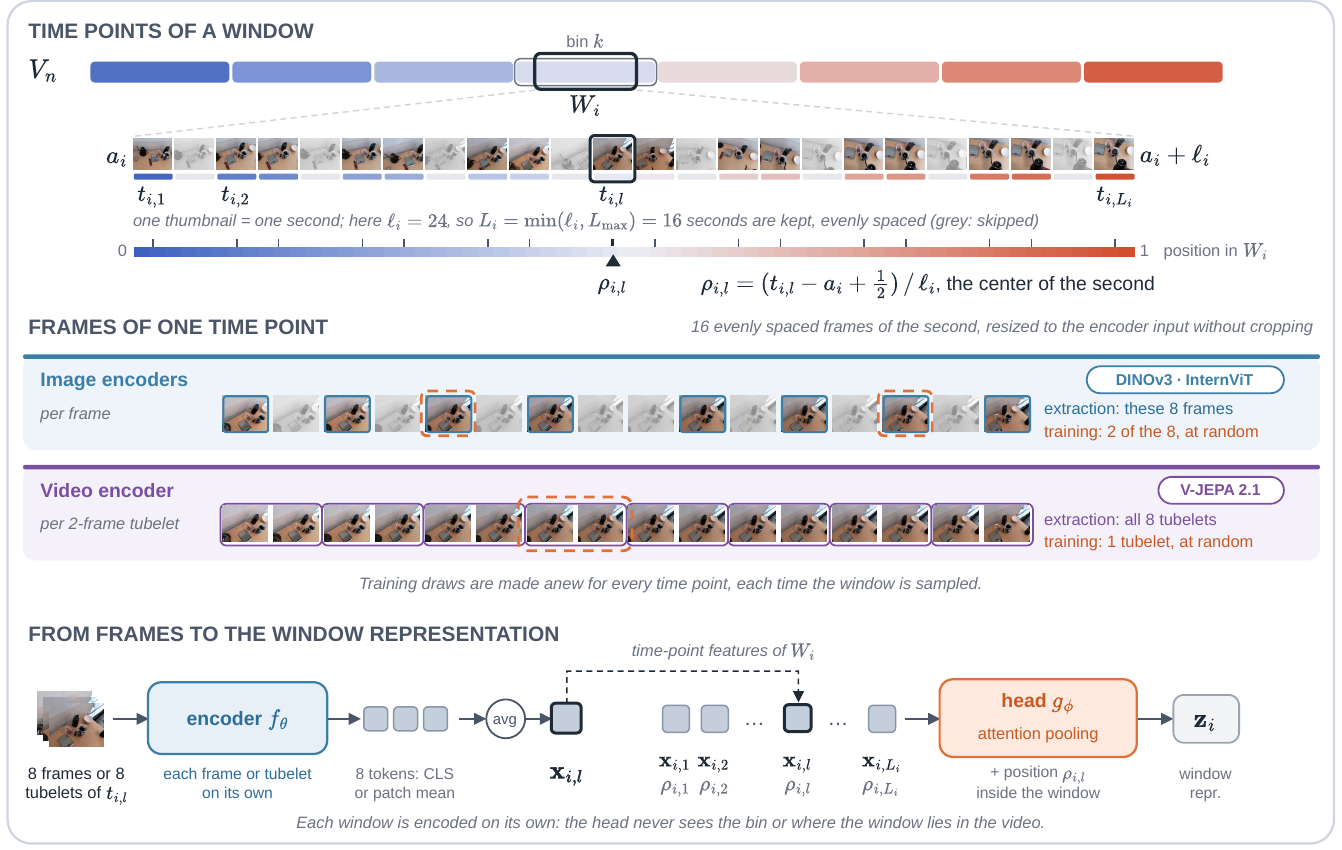}
  \caption{\textbf{Window encoding.} 
\textit{Time points of a window:} A window $W_i$ of $\ell_i$ seconds within bin $k$ yields $L_i = \min(\ell_i, L_{\max})$ ($L_{\max}=16$) evenly spaced time points $t_{i,l}$, each assigned a normalized within-window position $\rho_{i,l}$. 
\textit{Frames of one time point:} Each 1-s time point is represented by $16$ evenly spaced frames; image encoders sample $8$ frames during feature extraction ($2$ at random during post-training), whereas V-JEPA~2.1 uses all $8$ two-frame tubelets during extraction ($1$ at random during post-training). 
\textit{From frames to the window representation:} Each frame or tubelet is encoded independently by $f_\theta$, and their output tokens are averaged into a time-point feature $\mathbf{x}_{i,l}$; the pooling head $g_\phi$ then aggregates the $L_i$ features and their local positions $\rho_{i,l}$ into $\mathbf{z}_i$.}
  \label{fig:app_encoding}
\end{figure*}

\paragraph{Notation.}
We briefly review the notation from the main paper. 
The post-training set comprises $N$ instructional videos, where each video $V_n$ has duration $T_n$ seconds and demonstrates task $c_n$. 
We post-train the pretrained visual encoder $f_{\theta_0}$ into $f_\theta$. 
Each video is partitioned into $K$ equal temporal bins indexed by $k\in\{0,\dots,K-1\}$, and from each bin $k$ we sample a contiguous window $W_{n,k}=[a_{n,k},a_{n,k}+\ell_{n,k})$ with start time $a_{n,k}$ and duration $\ell_{n,k}$ in seconds. 
The temporal target of bin $k$ is the relative position of its center, $r_{n,k}=(k+\tfrac{1}{2})/K$. 
Indexing the windows in a training batch by $i$, we denote the window, its bin target, its bin index, and its source video by $W_i=[a_i,a_i+\ell_i)$, $r_i$, $k_i$, and $n(i)$, respectively. 
From each window $W_i$, we sample $L_i\le L_{\max}$ evenly spaced time points $t_{i,1},\dots,t_{i,L_i}$; the encoder $f_\theta$ maps each time point to a feature $\mathbf{x}_{i,l}\in\mathbb{R}^d$, and the pooling head $g_\phi$ aggregates them into a window representation $\mathbf{z}_i$ (see Fig.~\ref{fig:app_encoding}). 
For temporal supervision, \methodname{}-CE predicts the bin index $k_i$ from $\mathbf{z}_i$, \methodname{}-MSE predicts the normalized position of the window within its video, and \methodname{}-Rank compares each anchor window $i$ against all windows $\mathcal{G}_i$ of the same task using their normalized temporal distance $d_{ij}=|r_i-r_j|$ and the cosine similarity $s_{ij}$ between $\mathbf{z}_i$ and $\mathbf{z}_j$. 
Any additional symbols introduced in this supplement are defined where they first appear.

\begin{table}[t]
\centering
\resizebox{\linewidth}{!}{%
\begin{tabular}{@{}lccc@{}}
\toprule
 & DINOv3~\cite{simeoni2025dinov3} & V-JEPA 2.1~\cite{murlabadia2026vjepa2_1} & InternViT-300M~\cite{zhu2025internvl3} \\
\midrule
Architecture & ViT-L/16 & ViT-L & ViT-300M (from InternVL3-8B) \\
Input resolution (px) & $256$ & $384$ & $448$ \\
Readout token & CLS & mean of patch tokens & CLS \\
Frames per time point (post-training) & 2 random of 8 & 1 random tubelet of 8 & 2 random of 8 \\
Frames per time point (extraction) & 8 & 8 tubelets (16 frames) & 8 \\
Updated encoder blocks & last 8 of 24 & last 8 of 24 & last 8 of 24 \\
\midrule
\multicolumn{4}{@{}l}{\emph{Shared across all backbones and variants}} \\
\midrule
Post-training data & \multicolumn{3}{c}{HowToCaption: 46{,}408 videos, 1{,}996 tasks (COIN / CrossTask excluded)} \\
Batch construction & \multicolumn{3}{c}{8 tasks $\times$ 4 videos $\times$ $K{=}8$ bins $=$ 256 windows} \\
Max time points per window ($L_{\max}$) & \multicolumn{3}{c}{16} \\
Pooling head $g_\phi$ & \multicolumn{3}{c}{4 attention heads, $d_\kappa{=}16$, value dim.\ 256, $\mathbf{z}_i\in\mathbb{R}^{1024}$, Fourier position} \\
Head regularization & \multicolumn{3}{c}{Gaussian noise $\sigma{=}0.3$, input dropout $0.2$, output dropout $0.1$} \\
\methodname{}-Rank settings & \multicolumn{3}{c}{cosine similarity, $\psi{=}0.5$, within-task comparisons ($\mathcal{G}_i$)} \\
Optimizer & \multicolumn{3}{c}{AdamW, weight decay $0.01$} \\
Learning rate (head $g_\phi$) & \multicolumn{3}{c}{$10^{-3}$ (linear warm-up over 100 it., constant thereafter)} \\
Learning rate (encoder $f_\theta$) & \multicolumn{3}{c}{$0$ for 300 it., warm-up 500 it.\ to $3{\times}10^{-5}$, cosine to $3{\times}10^{-6}$ at 10k} \\
Gradient clipping & \multicolumn{3}{c}{max norm $1.0$ (encoder)} \\
Random seeds & \multicolumn{3}{c}{$0, 1, 2$} \\
\bottomrule
\end{tabular}}
\caption{\textbf{Post-training setup and hyperparameters.}
\textit{Top:} Backbone-specific architecture and sampling settings.
\textit{Bottom:} Training, pooling head, and optimization settings shared across all backbones and \methodname{} variants.}
\label{tab:supp_recipe}
\end{table}

\subsection{Post-Training Data}
\label{appendix:data}
We post-train on a curated subset of HowToCaption~\cite{shvetsova2024howtocaption}. 
To ensure sufficient multi-demonstration coverage and rich temporal structure, we sample $2{,}000$ tasks from those containing at least $48$ videos, and retain only videos partitioned by HowToCaption into at least $6$ non-overlapping segments (reflecting multiple distinct events over time), discarding any task left with fewer than $4$ videos. 
To prevent data leakage, we remove all videos overlapping with COIN~\cite{tang2019coin} or CrossTask~\cite{zhukov2019cross}, and hold out $900$ videos ($3$ from each of $300$ randomly selected tasks) for validation.

The resulting post-training split comprises $46{,}408$ videos across $1{,}996$ tasks ($4.3\%$ of HowToCaption), with a median of $24$ videos per task and a median video duration of $6.7$ minutes. 
Each video's task identity is taken from the HowTo100M task metadata~\cite{miech2019howto100m} that HowToCaption inherits (used only by \methodname{}-Rank to group demonstrations of the same task). 
Captions, narrations, and step-level annotations are never training targets of the three variants; HowToCaption segments are used only to filter the corpus (requiring at least six segments per video)\footnote{This filter uses only the number of segments per video. Segment text and timestamps are not used to sample windows, define targets, or select checkpoints.}, and only the \methodname{}-Rank+captions control (\cref{appendix:experiment_taskgraph}) uses caption embeddings.

\subsection{Temporal construction}
\label{appendix:windows}

\paragraph{Window sampling.}
We partition each video $V_n$ into $K$ non-overlapping temporal bins at one-second resolution. 
Bin $k \in \{0,\dots,K-1\}$ spans $[b_{n,k}, b_{n,k+1})$, where $b_{n,k}=\lfloor kT_n/K\rfloor$ and $B_{n,k}=b_{n,k+1}-b_{n,k}$ is its duration in seconds. 
To sample a contiguous window $W_{n,k}=[a_{n,k},a_{n,k}+\ell_{n,k})$ within bin $k$, we first draw its integer length uniformly between half the bin duration (rounded up) and the full bin duration, and then draw its integer start time uniformly among all positions that keep the window inside the bin:
\begin{equation}
\begin{aligned}
  \ell_{n,k} &\sim \mathcal{U}_{\mathbb{Z}}
    \big[\lceil B_{n,k}/2\rceil,\,B_{n,k}\big], \\
  a_{n,k} &\sim \mathcal{U}_{\mathbb{Z}}
    \big[b_{n,k},\,b_{n,k+1}-\ell_{n,k}\big],
\end{aligned}
\end{equation}
where $\mathcal{U}_{\mathbb{Z}}[u,v]$ denotes the discrete uniform distribution over integers $\{u,\dots,v\}$. 
When $B_{n,k}=1$, the bin is taken in full ($\ell_{n,k}=1$, $a_{n,k}=b_{n,k}$). 
Windows are resampled anew each time a video is drawn into a training batch; because each window remains strictly within its bin, windows from the same video never overlap and always preserve temporal order. 
We set $K=8$ unless stated otherwise.

\paragraph{Batch construction.}
To construct each training batch, we uniformly sample $8$ tasks and then uniformly draw $4$ videos per task. 
Each drawn video contributes one window from each of its $K$ temporal bins, yielding $M = 8 \times 4 \times K$ windows per batch ($256$ at $K=8$).

All three variants of \methodname{} share this batching procedure, but only \methodname{}-Rank uses task identities. 
Specifically, for each anchor window $i$, its comparison set $\mathcal{G}_i$ consists of the remaining $4K - 1$ windows belonging to the same task ($31$ at $K=8$). 
In contrast, \methodname{}-CE and \methodname{}-MSE evaluate their objectives independently on each window without using task identities.

\subsection{Window Encoding}
\label{appendix:encoding}
\paragraph{Time points.}
Video time is discretized into integer seconds, where second $t$ corresponds to the interval $[t, t+1)$. 
A window $W_i = [a_i, a_i + \ell_i)$ therefore spans $\ell_i$ seconds, from which we select $L_i = \min(\ell_i, L_{\max})$ evenly spaced seconds with $L_{\max} = 16$ (see Fig.~\ref{fig:app_encoding}, top):
\begin{equation}
  t_{i,l} = a_i + \operatorname{round}\!\Big(\tfrac{(l-1)(\ell_i-1)}{L_i-1}\Big), \qquad l=1,\dots,L_i,
\end{equation}
with $t_{i,1} = a_i$ when $L_i = 1$. 
We refer to these selected seconds as the \emph{time points} of the window, where $t_{i,l}$ indexes the $l$-th time point. 
Its normalized position within the window is defined by the center of that second, $\rho_{i,l} = (t_{i,l} - a_i + \tfrac{1}{2}) / \ell_i \in (0,1)$.

\paragraph{Frames per time point.}
From each 1-s time point, we decode $16$ evenly spaced frames and resize them to the backbone's input resolution without cropping. 
The image encoders, DINOv3~\cite{simeoni2025dinov3} and InternViT-300M~\cite{zhu2025internvl3}, encode $8$ evenly spaced frames from these $16$ during feature extraction, and $2$ frames drawn at random from those $8$ during post-training, serving as data augmentation while reducing backbone compute by $4\times$. 
V-JEPA~2.1~\cite{murlabadia2026vjepa2_1}, whose spatiotemporal tokens span two consecutive frames, encodes all $8$ non-overlapping two-frame tubelets during feature extraction and $1$ random tubelet during post-training. 
Each frame or tubelet is encoded independently, and the time-point feature $\mathbf{x}_{i,l}$ is computed by averaging the resulting representations across the sampled frames or tubelets (see Fig.~\ref{fig:app_encoding}, bottom), using:
\begin{itemize}
  \item the CLS token after the final normalization layer for DINOv3 ViT-L/16;
  \item the mean of all patch tokens for V-JEPA~2.1 ViT-L (which has no CLS token);
  \item the CLS token of the final layer for InternViT-300M (the vision encoder of InternVL3-8B).
\end{itemize}

\paragraph{Updated encoder blocks.}
We fine-tune the last 8 of the 24 transformer blocks and keep the first 16 blocks and the final normalization frozen. This follows the partial fine-tuning protocol of MAE~\cite{he2022masked}, in which tuning a few of ViT-L's 24 blocks comes close to full fine-tuning, and Omnivorous DINO~\cite{kabra2026mixed}, which also fine-tunes the last third of DINOv2~\cite{oquab2023dinov2}'s blocks. The early blocks compute generic visual features that we want to keep. Our objective changes how moments are arranged in the final representation, which the last blocks determine. 

\paragraph{Pooling head $g_\phi$.}
The attention pooling head aggregates the sequence $\{\mathbf{x}_{i,l}\}_{l=1}^{L_i}$ into $\mathbf{z}_i$ through four steps:
\begin{enumerate}
  \item \emph{Standardization.} Each time-point feature is standardized as $\bar{\mathbf{x}}_{i,l}=(\mathbf{x}_{i,l}-\boldsymbol{\mu})\oslash(\boldsymbol{\sigma}+10^{-6})$, where $\oslash$ denotes element-wise division. 
  The channel-wise statistics $\boldsymbol{\mu}$ and $\boldsymbol{\sigma}$ are estimated once using the frozen encoder $f_{\theta_0}$ over $63{,}961$ seconds from $1{,}000$ post-training videos, and are never computed on evaluation data.
  \item \emph{Augmentation (post-training only).} We add zero-mean Gaussian noise with standard deviation $0.3$ to $\bar{\mathbf{x}}_{i,l}$, followed by dropout with probability $p=0.2$.
  \item \emph{Within-window position.} The relative position inside the window enters via a learned linear projection $p_\phi$ of Fourier position features:
  \begin{equation}
    \mathbf{u}_{i,l}=\bar{\mathbf{x}}_{i,l}+p_\phi\big(\boldsymbol{\gamma}(\rho_{i,l})\big),
  \end{equation}
  where $\boldsymbol{\gamma}(\rho)=[\sin(\pi\omega_m\rho),\cos(\pi\omega_m\rho)]_{m=1}^{8}$ with frequencies $\omega_m$ logarithmically spaced in $[1,32]$.
  \item \emph{Attention pooling.} Each of the four attention heads ($h=1,\dots,4$) uses a learned query $\mathbf{q}_h\in\mathbb{R}^{16}$ alongside affine projections $\kappa_h$ (keys, $d_\kappa=16$) and $\nu_h$ (values, $256$ dimensions):
  \begin{equation}
\begin{aligned}
  \alpha^{(h)}_{i,l}
    &= \operatorname{softmax}_l\!\Big(
       \tfrac{\mathbf{q}_h^{\top}\kappa_h(\mathbf{u}_{i,l})}
             {\sqrt{d_\kappa}}
       \Big), \\
  \mathbf{z}^{(h)}_i
    &= \sum_{l=1}^{L_i}\alpha^{(h)}_{i,l}\,\nu_h(\mathbf{u}_{i,l}).
\end{aligned}
\end{equation}
  The head outputs are concatenated into $\mathbf{z}_i=[\mathbf{z}^{(1)}_i;\dots;\mathbf{z}^{(4)}_i]\in\mathbb{R}^{1024}$, with dropout ($p=0.1$) applied during post-training.
\end{enumerate}

\subsection{Optimization}
\label{appendix:optimisation}
We optimize all models using AdamW~\cite{loshchilov2019adamw} with weight decay $0.01$ and two parameter groups:
\begin{itemize}
  \item \emph{Pooling head $g_\phi$ and prediction layers:} peak learning rate $10^{-3}$, with a linear warm-up over the first $100$ iterations and held constant thereafter.
  \item \emph{Updated encoder blocks ($f_\theta$):} learning rate $0$ for the first $300$ iterations so that only the head (and prediction layer) is updated initially. 
  The learning rate then warms up linearly to $3\times10^{-5}$ over the next $500$ iterations and follows a cosine decay schedule targeting $3\times10^{-6}$ at iteration $10{,}000$, though post-training terminates much earlier (at about iteration $3{,}000$).
\end{itemize}

\paragraph{Early stopping, seeds, and checkpoints.}
We use the $900$ held-out validation videos from \cref{appendix:data} for early stopping. 
Every $250$ iterations, we evaluate the variant's objective on this validation set with the pooling head $g_\phi$ in evaluation mode (no Gaussian noise or dropout). 
Validation windows and frames (or tubelets) follow the same sampling rules as during post-training, but are drawn once with a fixed random seed so that every validation check evaluates identical inputs. 
We post-train three random seeds ($0$, $1$, and $2$) for each backbone--variant combination. 
The random seed controls batch composition as well as all stochastic choices: window sampling, frame or tubelet draws, head initialization, Gaussian noise, and dropout. 
All downstream evaluations use the resulting early-stopped checkpoints.

\paragraph{Selection of temporal granularity.}
We select the number of temporal bins $K$ on $900$ held-out HowToCaption validation videos ($300$ tasks) using \methodname{}-CE, independently of all downstream benchmarks.
Because \methodname{}-CE classifies windows into $K$ unordered bins, its validation cross-entropy is not directly comparable across values of $K$ (the uniform-chance loss scales as $\ln K$, and errors between adjacent and distant bins are penalized equally). 
Instead, we evaluate whether the post-trained encoder features preserve chronological progression across independent demonstrations of the same task without step annotations. 
Specifically, for every second of a validation video, we retrieve its nearest neighbor in another validation video of the same task by cosine similarity of the raw per-second encoder features, and compute Kendall's rank correlation $\tau$ between the relative timestamps of the queries and their retrieved matches.

\begin{figure}[t]
\centering
\includegraphics[width=\linewidth]{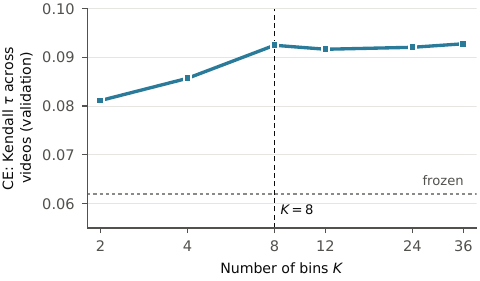}
\caption{\textbf{Selection of $K$ on the HowToCaption validation set.}
Kendall's rank correlation $\tau$ between the relative timestamps of each second and its nearest neighbor in another validation video of the same task, evaluated using raw per-second features of \methodname{}-CE ($900$ validation videos across $300$ tasks). 
The dotted horizontal line marks frozen DINOv3 ($0.062$), and the vertical dashed line marks the selected granularity $K{=}8$.}
\label{fig:supp_k_choice}
\end{figure}

As shown in \cref{fig:supp_k_choice}, \methodname{}-CE raises validation $\tau$ from $0.062$ (frozen DINOv3) to $0.081$ at $K=2$, $0.086$ at $K=4$, and $0.093$ at $K=8$ (a $50\%$ relative increase; absolute values remain modest because untrimmed YouTube videos contain substantial non-procedural footage such as intros, talking heads, and outros). 
Increasing $K$ further yields no additional gain, with $\tau$ plateauing at $0.092$--$0.093$ for $K \in \{12, 24, 36\}$. 
We therefore select $K=8$, the smallest granularity on this plateau, and fix it across all backbones and \methodname{} variants. 
The downstream sweep in Fig.~\ref{fig:exp_granularity} of the main paper confirms the same trend on trimmed egocentric videos with annotated steps: EgoPER step retrieval mAP peaks at $K=8$ for both \methodname{}-CE ($66.0$) and \methodname{}-Rank ($64.1$), and declines for finer partitions ($61.3$ and $60.9$ at $K=36$)\footnote{Single seed, as in the main paper.}.

\subsection{Feature Extraction}
\label{appendix:extraction}

For downstream evaluation, we retain only the post-trained encoder $f_\theta$, discarding the pooling head $g_\phi$ and all post-training prediction layers. 
We extract features for the frozen baselines in the exact same manner using the pretrained weights $f_{\theta_0}$.

\paragraph{Encoding each second.}
As in post-training (\cref{appendix:encoding}), we begin with $16$ evenly spaced frames decoded from each second of video. 
The image encoders, DINOv3 and InternViT-300M, encode $8$ of these frames individually at zero-based indices $\{0, 2, 4, 6, 9, 11, 13, 15\}$. 
V-JEPA~2.1 uses all $16$ frames, grouping them into $8$ consecutive two-frame tubelets and encoding each tubelet independently. 
We extract one feature vector per frame or tubelet using the readout token defined in \cref{appendix:encoding}, producing $8$ vectors per second for every backbone.

\paragraph{Features used for evaluation.}
By default, we average the $8$ vectors within each second into a single \emph{per-second feature}, which serves as the time-point representation for dense and segment-level tasks. 
For online action segmentation and online mistake detection, we instead keep the $8$ vectors separate as \emph{per-frame features}. 
Each vector is timestamped by its input frame or, for V-JEPA~2.1, by the second frame of its two-frame tubelet, which is the earliest moment it can be causally computed. 
A decision is therefore made at every encoded frame without accessing future frames, with frozen and post-trained encoders sharing the same causal alignment.

\section{Experiments and Results}
\label{appendix:experiments_results}
We provide additional experiments and results complementing Sec.~\ref{sec:experiments} of the main paper. 
Unless stated otherwise, \methodname{} results report the mean over three post-training seeds at $K=8$. 
Values after $\pm$ denote the half-width of 95\% bootstrap confidence intervals estimated from $2{,}000$ replicates, resampling test videos within each recipe and, for \methodname{}, also resampling post-training seeds (single-run baselines resample test videos only). 
We compute paired differences using identical bootstrap draws and report a difference as statistically significant when its 95\% confidence interval excludes zero.

\subsection{Online Evaluation Protocols}
\label{appendix:protocols}
\paragraph{Shared online setup.}
Both online tasks produce a prediction at every encoded frame, as detailed in \cref{appendix:extraction}. 
To represent each encoded frame, we pool per-frame features over the preceding $H$ seconds ($H \in \{8, 16\}$), forming its \emph{causal history}. 
For each training video, we construct a retrieval memory containing one entry per second: taking the last feature in that second as the endpoint, we average all per-frame features within the preceding $H$ seconds. 
Unless noted otherwise, predictions at the encoded frames are smoothed with the causal mode filter of ESTANet~\cite{lee2026estanet}, spanning $24$ encoded frames ($3$\,s).

\paragraph{Online action segmentation.}
We follow the train/test splits released with ProTAS~\cite{shen2024progress} for EgoPER. 
Features are channel-standardized using the training set statistics before pooling. 
For each recipe, the retrieval memory stores one entry per second of its training videos, labeled with the step active at the midpoint of that second. 
At each test frame, the $k=10$ nearest memory entries vote for their step labels weighted by cosine similarity, and we predict the step with the highest total weight. 
Predictions are smoothed with the causal 3-s mode filter of ESTANet~\cite{lee2026estanet}. 
We report frame Accuracy, Edit score, and segment F1@$\{10, 25, 50\}$, averaged across recipes. 
As a supervised baseline, we train ProTAS~\cite{shen2024progress} on frozen per-frame features for $50$ epochs across three random seeds, evaluating the final checkpoint of each run.

\begin{figure*}[tbp]
\centering
\includegraphics[width=\linewidth]{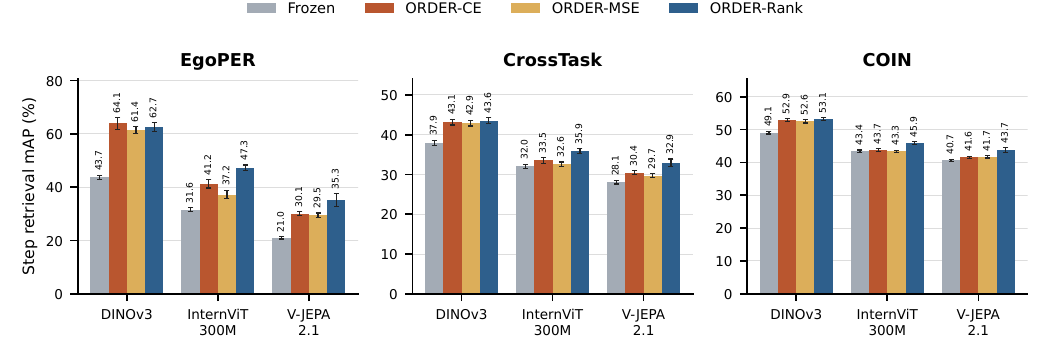}
\caption{\textbf{Step retrieval across backbones and datasets.}
Step retrieval mAP (\%) on EgoPER, CrossTask, and COIN using features from the pretrained encoder $f_{\theta_0}$ (Frozen) and the post-trained encoder $f_\theta$ for each variant of \methodname{} ($K=8$ bins). 
Bars report the mean over three post-training seeds (or a single model for the frozen encoder), and whiskers denote 95\% bootstrap confidence intervals over test videos and post-training seeds (test videos only for the frozen encoder).}
\label{fig:supp_retr_step}
\end{figure*}

\paragraph{Online mistake detection.}
We use the dataset split and evaluation protocol of ESTANet~\cite{lee2026estanet} on EgoPER. 
For each recipe, the retrieval memory contains one entry per second of the error-free training videos, while the $188$ test videos include both normal and erroneous executions. 
Using raw $\ell_2$-normalized features, we define the novelty score of a test frame as one minus its mean cosine similarity to the $k=10$ nearest memory entries. 
A frame is flagged as an error when its novelty score exceeds the 95th percentile of leave-one-video-out training novelty scores (computed by scoring each training frame against a memory excluding its own video), and predictions are smoothed with the same causal 3-s mode filter. 
We report segment F1@$\{10, 25, 50\}$ over normal and error segments, averaged across the five recipes. 
As a supervised baseline, we train ESTANet~\cite{lee2026estanet} using its official implementation on frozen per-frame features for each backbone across three random seeds.

\begin{table*}[tbp]
\centering
\caption{
\textbf{Online action segmentation on EgoPER across all metrics and backbones.}
We report frame accuracy (Acc), edit score (Edit), and segment F1 at IoU thresholds $0.10$, $0.25$, and $0.50$, averaged across the five recipes.
All methods predict at every encoded frame and apply ESTANet~\cite {lee2026estanet} 's causal 3-s mode filter.
\textbf{Supervised baselines (shaded):} ProTAS~\cite{shen2024progress} is trained on frame-wise step labels from the EgoPER training videos using frozen backbone features (three training seeds).
\textbf{Training-free memory readout:} \textit{Frozen} and \textit{\methodname{}} use a non-parametric $k$-NN readout ($k=10$) over features averaged across the preceding $H$ seconds. The retrieval memory contains labeled histories from the training videos of the same recipe; no segmentation model is trained.
\methodname{} results are averaged over three post-training seeds.
Values after $\pm$ are half-widths of 95\% bootstrap confidence intervals over test videos and seeds (test videos only for frozen features).
\textbf{Bold} indicates the highest training-free mean per metric, backbone, and history length.
$^\dagger$Results reported from~\cite{shen2024progress}.
}
\label{tab:supp_seg_combined}
\small
\setlength{\tabcolsep}{4pt}
\renewcommand{\arraystretch}{1.12}

\begin{tabular}{@{}lcrrrrr@{}}
\toprule
Method & $H$ (s) & Acc & Edit & F1@10 & F1@25 & F1@50 \\
\midrule

\multicolumn{7}{@{}l}{\textit{I3D features}} \\
\rowcolor{gray!12}
ProTAS~\cite{shen2024progress} (supervised)$^\dagger$
& -- & $70.2$ & $60.7$ & $65.4$ & $61.2$ & $46.3$ \\

\midrule
\multicolumn{7}{@{}l}{\textit{DINOv3}} \\
\rowcolor{gray!12}
ProTAS~\cite{shen2024progress} (supervised)
& -- & $77.1{\scriptstyle\,\pm\,1.5}$ & $84.7{\scriptstyle\,\pm\,2.7}$ & $86.6{\scriptstyle\,\pm\,2.6}$ & $83.8{\scriptstyle\,\pm\,2.8}$ & $68.6{\scriptstyle\,\pm\,3.4}$ \\
\cmidrule(l){1-7}
Frozen & 8
& $57.7{\scriptstyle\,\pm\,2.3}$ & $55.8{\scriptstyle\,\pm\,3.3}$ & $59.5{\scriptstyle\,\pm\,2.9}$ & $51.4{\scriptstyle\,\pm\,3.3}$ & $27.7{\scriptstyle\,\pm\,2.8}$ \\
\methodname{}-CE & 8
& $\mathbf{66.8}{\scriptstyle\,\pm\,1.8}$ & $\mathbf{70.5}{\scriptstyle\,\pm\,2.6}$ & $\mathbf{75.2}{\scriptstyle\,\pm\,2.4}$ & $\mathbf{68.6}{\scriptstyle\,\pm\,2.5}$ & $\mathbf{42.5}{\scriptstyle\,\pm\,3.0}$ \\
\methodname{}-MSE & 8
& $65.9{\scriptstyle\,\pm\,1.8}$ & $69.1{\scriptstyle\,\pm\,2.9}$ & $73.1{\scriptstyle\,\pm\,2.6}$ & $66.4{\scriptstyle\,\pm\,2.6}$ & $41.7{\scriptstyle\,\pm\,3.5}$ \\
\methodname{}-Rank & 8
& $66.6{\scriptstyle\,\pm\,1.9}$ & $69.4{\scriptstyle\,\pm\,2.7}$ & $73.8{\scriptstyle\,\pm\,2.4}$ & $67.6{\scriptstyle\,\pm\,2.7}$ & $\mathbf{42.5}{\scriptstyle\,\pm\,3.2}$ \\
\cmidrule(l){1-7}
Frozen & 16
& $53.6{\scriptstyle\,\pm\,2.8}$ & $60.3{\scriptstyle\,\pm\,3.3}$ & $60.2{\scriptstyle\,\pm\,3.0}$ & $51.1{\scriptstyle\,\pm\,3.4}$ & $28.6{\scriptstyle\,\pm\,3.3}$ \\
\methodname{}-CE & 16
& $\mathbf{62.0}{\scriptstyle\,\pm\,2.3}$ & $70.0{\scriptstyle\,\pm\,3.6}$ & $\mathbf{72.3}{\scriptstyle\,\pm\,2.8}$ & $63.0{\scriptstyle\,\pm\,3.0}$ & $\mathbf{39.8}{\scriptstyle\,\pm\,2.8}$ \\
\methodname{}-MSE & 16
& $61.0{\scriptstyle\,\pm\,2.0}$ & $68.2{\scriptstyle\,\pm\,2.8}$ & $70.2{\scriptstyle\,\pm\,2.5}$ & $61.0{\scriptstyle\,\pm\,2.7}$ & $38.1{\scriptstyle\,\pm\,3.0}$ \\
\methodname{}-Rank & 16
& $61.8{\scriptstyle\,\pm\,2.2}$ & $\mathbf{70.9}{\scriptstyle\,\pm\,3.0}$ & $71.8{\scriptstyle\,\pm\,2.6}$ & $\mathbf{63.3}{\scriptstyle\,\pm\,2.9}$ & $38.7{\scriptstyle\,\pm\,3.4}$ \\

\midrule
\multicolumn{7}{@{}l}{\textit{InternViT-300M}} \\
\rowcolor{gray!12}
ProTAS~\cite{shen2024progress} (supervised)
& -- & $77.4{\scriptstyle\,\pm\,1.7}$ & $84.0{\scriptstyle\,\pm\,3.2}$ & $86.6{\scriptstyle\,\pm\,2.8}$ & $83.8{\scriptstyle\,\pm\,3.2}$ & $70.8{\scriptstyle\,\pm\,4.0}$ \\
\cmidrule(l){1-7}
Frozen & 8
& $57.3{\scriptstyle\,\pm\,2.1}$ & $52.3{\scriptstyle\,\pm\,2.6}$ & $57.9{\scriptstyle\,\pm\,2.2}$ & $48.5{\scriptstyle\,\pm\,2.1}$ & $25.6{\scriptstyle\,\pm\,2.6}$ \\
\methodname{}-CE & 8
& $61.6{\scriptstyle\,\pm\,2.0}$ & $58.7{\scriptstyle\,\pm\,3.0}$ & $63.9{\scriptstyle\,\pm\,2.5}$ & $55.1{\scriptstyle\,\pm\,3.1}$ & $31.0{\scriptstyle\,\pm\,3.1}$ \\
\methodname{}-MSE & 8
& $60.7{\scriptstyle\,\pm\,2.0}$ & $56.8{\scriptstyle\,\pm\,2.9}$ & $62.1{\scriptstyle\,\pm\,2.2}$ & $53.3{\scriptstyle\,\pm\,2.4}$ & $30.3{\scriptstyle\,\pm\,2.5}$ \\
\methodname{}-Rank & 8
& $\mathbf{62.4}{\scriptstyle\,\pm\,1.8}$ & $\mathbf{60.0}{\scriptstyle\,\pm\,2.9}$ & $\mathbf{66.4}{\scriptstyle\,\pm\,2.4}$ & $\mathbf{57.3}{\scriptstyle\,\pm\,2.6}$ & $\mathbf{32.2}{\scriptstyle\,\pm\,2.8}$ \\
\cmidrule(l){1-7}
Frozen & 16
& $52.4{\scriptstyle\,\pm\,2.6}$ & $56.4{\scriptstyle\,\pm\,3.6}$ & $57.9{\scriptstyle\,\pm\,3.4}$ & $46.8{\scriptstyle\,\pm\,3.3}$ & $24.1{\scriptstyle\,\pm\,3.3}$ \\
\methodname{}-CE & 16
& $56.0{\scriptstyle\,\pm\,2.4}$ & $61.4{\scriptstyle\,\pm\,4.0}$ & $61.6{\scriptstyle\,\pm\,3.1}$ & $52.9{\scriptstyle\,\pm\,3.5}$ & $30.1{\scriptstyle\,\pm\,3.7}$ \\
\methodname{}-MSE & 16
& $55.0{\scriptstyle\,\pm\,2.4}$ & $58.4{\scriptstyle\,\pm\,3.0}$ & $59.7{\scriptstyle\,\pm\,2.7}$ & $51.5{\scriptstyle\,\pm\,2.9}$ & $28.9{\scriptstyle\,\pm\,2.9}$ \\
\methodname{}-Rank & 16
& $\mathbf{57.2}{\scriptstyle\,\pm\,2.4}$ & $\mathbf{62.1}{\scriptstyle\,\pm\,3.3}$ & $\mathbf{62.8}{\scriptstyle\,\pm\,2.9}$ & $\mathbf{54.0}{\scriptstyle\,\pm\,3.2}$ & $\mathbf{30.5}{\scriptstyle\,\pm\,3.5}$ \\

\midrule
\multicolumn{7}{@{}l}{\textit{V-JEPA 2.1}} \\
\rowcolor{gray!12}
ProTAS~\cite{shen2024progress} (supervised)
& -- & $74.8{\scriptstyle\,\pm\,1.9}$ & $80.0{\scriptstyle\,\pm\,3.7}$ & $82.3{\scriptstyle\,\pm\,3.5}$ & $79.3{\scriptstyle\,\pm\,3.5}$ & $63.8{\scriptstyle\,\pm\,4.0}$ \\
\cmidrule(l){1-7}
Frozen & 8
& $47.1{\scriptstyle\,\pm\,3.0}$ & $41.2{\scriptstyle\,\pm\,2.6}$ & $42.8{\scriptstyle\,\pm\,3.2}$ & $33.8{\scriptstyle\,\pm\,3.3}$ & $18.1{\scriptstyle\,\pm\,2.7}$ \\
\methodname{}-CE & 8
& $60.0{\scriptstyle\,\pm\,2.1}$ & $\mathbf{54.1}{\scriptstyle\,\pm\,3.0}$ & $59.3{\scriptstyle\,\pm\,3.1}$ & $\mathbf{51.7}{\scriptstyle\,\pm\,3.4}$ & $28.8{\scriptstyle\,\pm\,3.0}$ \\
\methodname{}-MSE & 8
& $57.9{\scriptstyle\,\pm\,2.1}$ & $50.0{\scriptstyle\,\pm\,2.7}$ & $55.3{\scriptstyle\,\pm\,2.8}$ & $46.9{\scriptstyle\,\pm\,2.9}$ & $27.0{\scriptstyle\,\pm\,2.6}$ \\
\methodname{}-Rank & 8
& $\mathbf{60.3}{\scriptstyle\,\pm\,2.2}$ & $53.7{\scriptstyle\,\pm\,2.7}$ & $\mathbf{59.9}{\scriptstyle\,\pm\,2.6}$ & $50.8{\scriptstyle\,\pm\,3.1}$ & $\mathbf{28.9}{\scriptstyle\,\pm\,3.3}$ \\
\cmidrule(l){1-7}
Frozen & 16
& $42.1{\scriptstyle\,\pm\,3.1}$ & $44.7{\scriptstyle\,\pm\,3.1}$ & $43.6{\scriptstyle\,\pm\,3.7}$ & $32.5{\scriptstyle\,\pm\,3.4}$ & $15.6{\scriptstyle\,\pm\,2.8}$ \\
\methodname{}-CE & 16
& $53.8{\scriptstyle\,\pm\,2.3}$ & $54.8{\scriptstyle\,\pm\,3.4}$ & $57.4{\scriptstyle\,\pm\,3.1}$ & $\mathbf{49.5}{\scriptstyle\,\pm\,3.1}$ & $27.7{\scriptstyle\,\pm\,3.1}$ \\
\methodname{}-MSE & 16
& $51.9{\scriptstyle\,\pm\,2.3}$ & $52.0{\scriptstyle\,\pm\,3.3}$ & $54.9{\scriptstyle\,\pm\,3.1}$ & $47.0{\scriptstyle\,\pm\,3.0}$ & $25.6{\scriptstyle\,\pm\,3.5}$ \\
\methodname{}-Rank & 16
& $\mathbf{54.2}{\scriptstyle\,\pm\,2.4}$ & $\mathbf{56.1}{\scriptstyle\,\pm\,3.4}$ & $\mathbf{58.5}{\scriptstyle\,\pm\,3.1}$ & $49.2{\scriptstyle\,\pm\,3.6}$ & $\mathbf{28.2}{\scriptstyle\,\pm\,2.9}$ \\

\bottomrule
\end{tabular}
\end{table*}

\subsection{Analysis of Temporal Supervision}
\label{appendix:experiment_temporal_controls}

\paragraph{Step retrieval across backbones.}
We evaluate whether post-training with \methodname{} improves zero-shot step retrieval using the encoder features alone, discarding the pooling head $g_\phi$. 
Each annotated step segment of a test video is represented by the mean of its per-second features and used as a query against step segments from other test videos of the same task. 
Candidates are ranked by cosine similarity, treating segments with the same step label as relevant when computing mAP over all queries. 
No component is trained on the target dataset. 
Fig.~\ref{fig:supp_retr_step} extends Fig.~\ref{fig:exp_backbones} of the main paper across EgoPER, CrossTask, and COIN, reporting all three variants of \methodname{} across three pretrained backbones and three post-training seeds\footnote{Fig.~\ref{fig:exp_backbones} of the main paper shows a single post-training seed; here we report the mean over three seeds, so individual values differ (e.g., 66.0 vs. 64.1 for ORDER-CE on DINOv3).}.

Across the $27$ backbone--dataset--variant combinations,
post-training improves mean step retrieval mAP in $26$ cases,
with $25$ yielding statistically significant gains over the
corresponding frozen encoder (i.e., the 95\% bootstrap confidence
interval of the paired difference excludes zero).
The largest gains occur on EgoPER, where mAP increases by
$+17.7$ to $+20.4$ points on DINOv3
($43.7 \to 61.4$--$64.1$), by $+5.6$ to $+15.7$ on
InternViT-300M ($31.6 \to 37.2$--$47.3$), and by
$+8.5$ to $+14.3$ on V-JEPA~2.1
($21.0 \to 29.5$--$35.3$).

The improvements extend to CrossTask and COIN.
On DINOv3, all three variants improve mAP by $+5.0$ to
$+5.7$ points on CrossTask and $+3.5$ to $+4.0$ on COIN.
On InternViT-300M, the gains range from $+0.6$ to $+3.9$
on CrossTask, while \methodname{}-Rank raises COIN mAP
from $43.4$ to $45.9$ ($+2.5$).
The other two variants show no significant difference
from the frozen encoder on COIN ($+0.3$ for CE and
$-0.1$ for MSE), accounting for the only two
non-significant comparisons.
On V-JEPA~2.1, post-training improves mAP by $+1.6$
to $+4.8$ on CrossTask and $+0.9$ to $+3.0$ on COIN.

The strongest variant depends on the pretrained backbone.
On DINOv3, \methodname{}-CE achieves the highest mAP
on EgoPER, while \methodname{}-Rank leads on CrossTask
and COIN.
In contrast, \methodname{}-Rank achieves the highest mAP
among the three variants on both InternViT-300M and
V-JEPA~2.1 across all three datasets.
These results show that temporal post-training improves
step retrieval across different pretrained encoders and
datasets, with similarity ranking particularly effective
on InternViT-300M and V-JEPA~2.1.

\subsection{Downstream Procedural Tasks}
\label{appendix:experiment_backbone_transfer}

\paragraph{Online action segmentation on EgoPER.}
\Cref{tab:supp_seg_combined} extends the left panel of Fig.~\ref{fig:exp_online_transfer}
in the main paper to all five metrics and three backbones.
With an 8-s causal history, all three \methodname{} variants
improve every metric over the corresponding frozen backbone
(45 out of 45 comparisons).
F1@10 rises from 59.5 to 73.1--75.2 on DINOv3
($+13.6$ to $+15.7$ points), from 57.9 to 62.1--66.4
on InternViT-300M ($+4.2$ to $+8.5$), and from 42.8
to 55.3--59.9 on V-JEPA~2.1 ($+12.5$ to $+17.1$).
Frame accuracy, Edit, F1@25, and F1@50 also improve across all backbones.

Extending the history to 16-s reduces frame accuracy
for every memory readout, but all three \methodname{}
variants still outperform their frozen counterparts on
every metric and backbone (45 out of 45 comparisons).
These results show that temporal post-training improves
training-free action segmentation across different objectives
and visual backbones, even with longer causal histories.

ProTAS~\cite{shen2024progress}, trained with frame-wise
step labels from the same training videos, remains
substantially stronger than the training-free memory
readout on all three backbones.
It achieves 82.3--86.6 F1@10 and 63.8--70.8 F1@50,
compared with 59.9--75.2 and 28.9--42.5 for the best
memory-readout results at $H=8$, respectively.

\begin{table}[tbp]
\centering
\caption{\textbf{Online mistake detection on EgoPER across all backbones.} 
We report segment F1 at IoU thresholds $0.10$, $0.25$, and $0.50$ over normal and error segments, averaged across the five recipes. 
All methods predict at every encoded frame and apply the causal 3-s mode filter of ESTANet~\cite{lee2026estanet}. 
\textbf{Supervised baselines (shaded):} Models are trained on frame-wise action labels from error-free training videos; \textit{Reported} rows use Ego4D-pretrained TimeSformer features (with PREGO and DTGL retrained by the ESTANet authors), whereas \textit{ESTANet (supervised)} runs the official implementation atop frozen per-frame features of each backbone (three seeds). 
\textbf{Training-free memory readout:} \textit{Frozen} and \textit{\methodname{}} rows compute the distance from the causal $H$-second history window (raw $\ell_2$-normalized features) to its $k=10$ nearest windows in the error-free training videos, thresholded at the 95th percentile of leave-one-video-out training scores without detector training or labels (\methodname{} averaged over three post-training seeds). 
Values after $\pm$ denote the half-width of the 95\% bootstrap confidence interval across test videos (and seeds). 
\textbf{Bold} indicates the best training-free mean per metric, backbone, and window $H$.}
\label{tab:supp_egoper_md}
\footnotesize
\setlength{\tabcolsep}{4pt}
\renewcommand{\arraystretch}{1.1}
\begingroup
\setbox0=\hbox{%
\begin{tabular}{@{}lcrrr@{}}
\toprule
Method & $H$ (s) & F1@10 & F1@25 & F1@50 \\
\midrule
\multicolumn{5}{@{}l}{\textit{Reported (TimeSformer features)}} \\
\rowcolor{gray!12} PREGO (supervised, reported in~\cite{lee2026estanet}) & -- & $41.2$ & $28.1$ & $12.2$ \\
\rowcolor{gray!12} DTGL (supervised, reported in~\cite{lee2026estanet}) & -- & $39.6$ & $33.8$ & $20.9$ \\
\rowcolor{gray!12} ESTANet~\cite{lee2026estanet} (supervised, reported) & -- & $47.2$ & $37.8$ & $21.6$ \\
\midrule
\multicolumn{5}{@{}l}{\textit{DINOv3}} \\
\rowcolor{gray!12} ESTANet~\cite{lee2026estanet} (supervised) & -- & $45.9{\scriptstyle\,\pm\,1.8}$ & $37.6{\scriptstyle\,\pm\,1.9}$ & $22.7{\scriptstyle\,\pm\,1.8}$ \\
\cmidrule(l){1-5}
Frozen & 8 & $44.5{\scriptstyle\,\pm\,2.1}$ & $33.9{\scriptstyle\,\pm\,2.1}$ & $15.4{\scriptstyle\,\pm\,2.1}$ \\
\methodname{}-CE & 8 & $\mathbf{47.8}{\scriptstyle\,\pm\,1.9}$ & $\mathbf{37.4}{\scriptstyle\,\pm\,2.3}$ & $16.7{\scriptstyle\,\pm\,1.8}$ \\
\methodname{}-MSE & 8 & $45.7{\scriptstyle\,\pm\,1.9}$ & $37.1{\scriptstyle\,\pm\,2.0}$ & $16.5{\scriptstyle\,\pm\,1.8}$ \\
\methodname{}-Rank & 8 & $46.5{\scriptstyle\,\pm\,1.9}$ & $37.3{\scriptstyle\,\pm\,2.3}$ & $\mathbf{17.8}{\scriptstyle\,\pm\,1.8}$ \\
\cmidrule(l){1-5}
Frozen & 16 & $44.5{\scriptstyle\,\pm\,2.0}$ & $35.2{\scriptstyle\,\pm\,2.1}$ & $16.5{\scriptstyle\,\pm\,2.1}$ \\
\methodname{}-CE & 16 & $46.4{\scriptstyle\,\pm\,2.0}$ & $36.4{\scriptstyle\,\pm\,2.1}$ & $16.8{\scriptstyle\,\pm\,2.0}$ \\
\methodname{}-MSE & 16 & $46.2{\scriptstyle\,\pm\,2.0}$ & $35.9{\scriptstyle\,\pm\,1.8}$ & $16.8{\scriptstyle\,\pm\,1.9}$ \\
\methodname{}-Rank & 16 & $\mathbf{46.7}{\scriptstyle\,\pm\,2.2}$ & $\mathbf{36.8}{\scriptstyle\,\pm\,1.9}$ & $\mathbf{18.0}{\scriptstyle\,\pm\,2.0}$ \\
\midrule
\multicolumn{5}{@{}l}{\textit{InternViT-300M}} \\
\rowcolor{gray!12} ESTANet~\cite{lee2026estanet} (supervised) & -- & $46.7{\scriptstyle\,\pm\,2.1}$ & $36.3{\scriptstyle\,\pm\,1.7}$ & $21.2{\scriptstyle\,\pm\,1.9}$ \\
\cmidrule(l){1-5}
Frozen & 8 & $40.5{\scriptstyle\,\pm\,1.9}$ & $32.0{\scriptstyle\,\pm\,1.8}$ & $13.5{\scriptstyle\,\pm\,1.7}$ \\
\methodname{}-CE & 8 & $41.5{\scriptstyle\,\pm\,2.0}$ & $31.3{\scriptstyle\,\pm\,1.7}$ & $13.1{\scriptstyle\,\pm\,1.6}$ \\
\methodname{}-MSE & 8 & $40.8{\scriptstyle\,\pm\,1.9}$ & $31.6{\scriptstyle\,\pm\,1.9}$ & $13.0{\scriptstyle\,\pm\,1.7}$ \\
\methodname{}-Rank & 8 & $\mathbf{43.6}{\scriptstyle\,\pm\,2.0}$ & $\mathbf{33.4}{\scriptstyle\,\pm\,2.1}$ & $\mathbf{14.9}{\scriptstyle\,\pm\,1.7}$ \\
\cmidrule(l){1-5}
Frozen & 16 & $41.6{\scriptstyle\,\pm\,2.1}$ & $32.9{\scriptstyle\,\pm\,1.8}$ & $\mathbf{14.0}{\scriptstyle\,\pm\,1.9}$ \\
\methodname{}-CE & 16 & $41.1{\scriptstyle\,\pm\,2.1}$ & $32.9{\scriptstyle\,\pm\,1.8}$ & $13.3{\scriptstyle\,\pm\,2.1}$ \\
\methodname{}-MSE & 16 & $41.6{\scriptstyle\,\pm\,2.0}$ & $\mathbf{33.4}{\scriptstyle\,\pm\,1.8}$ & $13.3{\scriptstyle\,\pm\,2.0}$ \\
\methodname{}-Rank & 16 & $\mathbf{42.4}{\scriptstyle\,\pm\,2.1}$ & $33.4{\scriptstyle\,\pm\,2.1}$ & $13.8{\scriptstyle\,\pm\,2.1}$ \\
\midrule
\multicolumn{5}{@{}l}{\textit{V-JEPA 2.1}} \\
\rowcolor{gray!12} ESTANet~\cite{lee2026estanet} (supervised) & -- & $43.2{\scriptstyle\,\pm\,1.8}$ & $34.3{\scriptstyle\,\pm\,1.7}$ & $18.7{\scriptstyle\,\pm\,1.7}$ \\
\cmidrule(l){1-5}
Frozen & 8 & $40.1{\scriptstyle\,\pm\,2.2}$ & $31.6{\scriptstyle\,\pm\,2.2}$ & $14.2{\scriptstyle\,\pm\,2.0}$ \\
\methodname{}-CE & 8 & $\mathbf{43.0}{\scriptstyle\,\pm\,2.0}$ & $33.0{\scriptstyle\,\pm\,1.9}$ & $15.1{\scriptstyle\,\pm\,1.9}$ \\
\methodname{}-MSE & 8 & $41.8{\scriptstyle\,\pm\,2.0}$ & $32.0{\scriptstyle\,\pm\,2.0}$ & $14.7{\scriptstyle\,\pm\,1.9}$ \\
\methodname{}-Rank & 8 & $42.2{\scriptstyle\,\pm\,2.3}$ & $\mathbf{33.2}{\scriptstyle\,\pm\,2.0}$ & $\mathbf{15.3}{\scriptstyle\,\pm\,2.0}$ \\
\cmidrule(l){1-5}
Frozen & 16 & $37.5{\scriptstyle\,\pm\,2.2}$ & $30.4{\scriptstyle\,\pm\,2.0}$ & $13.1{\scriptstyle\,\pm\,2.0}$ \\
\methodname{}-CE & 16 & $\mathbf{41.2}{\scriptstyle\,\pm\,2.1}$ & $30.9{\scriptstyle\,\pm\,2.0}$ & $\mathbf{14.2}{\scriptstyle\,\pm\,1.9}$ \\
\methodname{}-MSE & 16 & $40.9{\scriptstyle\,\pm\,2.1}$ & $\mathbf{31.8}{\scriptstyle\,\pm\,1.9}$ & $13.6{\scriptstyle\,\pm\,1.8}$ \\
\methodname{}-Rank & 16 & $40.2{\scriptstyle\,\pm\,2.0}$ & $31.2{\scriptstyle\,\pm\,1.8}$ & $14.0{\scriptstyle\,\pm\,1.8}$ \\
\bottomrule
\end{tabular}}%
\ifdim\wd0>\linewidth
    \resizebox{\linewidth}{!}{\box0}%
\else
    \makebox[\linewidth][c]{\box0}%
\fi
\endgroup
\end{table}

\paragraph{Online mistake detection on EgoPER.}
\Cref{tab:supp_egoper_md} extends the right panel of Fig.~\ref{fig:exp_online_transfer} in the main paper to all backbones and overlap thresholds.
With an 8-s causal history, post-training improves performance over the frozen encoders on DINOv3 and V-JEPA~2.1. On InternViT-300M, all three variants improve F1@10, and \methodname{}-Rank improves all three thresholds.
With a longer history of 16-s, gains persist on DINOv3 and V-JEPA~2.1, while InternViT-300M remains close to its frozen baseline.

We also compare against ESTANet~\cite{lee2026estanet}, retrained on the same frozen backbone features using frame-wise action supervision.
On DINOv3, \methodname{}-CE reaches 47.8 F1@10 and 37.4 F1@25, compared with 45.9 and 37.6 for ESTANet, with no significant differences.
On V-JEPA~2.1, CE similarly approaches ESTANet at F1@10 (43.0 vs.\ 43.2).
However, ESTANet retains a significant advantage at F1@50 across all three backbones, including 22.7 against 17.8 for the best DINOv3 memory-readout result at $H=8$.
These findings show that temporal post-training improves training-free mistake detection, particularly at lower overlap thresholds, while supervised methods remain more accurate at localizing error boundaries.

\begin{table*}[t]
\centering
\definecolor{avg}{gray}{0.93}
\newcolumntype{A}{>{\columncolor{avg}}c}
\newcommand{\std}[1]{{\tiny\,\textcolor{black!55}{$\pm$#1}}}
\caption{
\textbf{Recognition and forecasting benchmark on CrossTask and COIN.}
Keystep recognition (SR), task recognition (TR), and keystep forecasting (SF) using an MLP or Transformer head, together with the dataset average across all six metrics.
The top block reports previously published results, as reported in~\cite{ashutosh2023taskgraph}; these methods differ in backbone and pretraining data, so they are not directly comparable with each other or with the DINOv3 rows and are given for reference. 
The bottom blocks evaluate DINOv3, either frozen or post-trained on HowToCaption with the TaskGraph objective or \methodname{}-CE, \methodname{}-MSE, and \methodname{}-Rank ($K=8$ bins); \methodname{}-Rank+captions adds the cosine distance between HowToCaption sentence embeddings to the temporal distance between windows.
All rows use backbone features only.
DINOv3 results use a single post-training seed and report mean $\pm$ standard deviation over three downstream-head seeds.
Bold and underlined values denote the best and second-best results within the DINOv3 experiments, respectively.
}
\label{tab:appendix_downstream}
\footnotesize
\setlength{\tabcolsep}{2.5pt}
\resizebox{\textwidth}{!}{%
\begin{tabular}{l >{\scriptsize}l ccc ccc A ccc ccc A}
\toprule
 & & \multicolumn{7}{c}{CrossTask} & \multicolumn{7}{c}{COIN} \\
\cmidrule(lr){3-9}\cmidrule(lr){10-16}
 & & \multicolumn{3}{c}{MLP} & \multicolumn{3}{c}{Transformer} & \multicolumn{1}{c}{} & \multicolumn{3}{c}{MLP} & \multicolumn{3}{c}{Transformer} & \multicolumn{1}{c}{} \\
\cmidrule(lr){3-5}\cmidrule(lr){6-8}\cmidrule(lr){10-12}\cmidrule(lr){13-15}
Method & \multicolumn{1}{l}{Supervision} & SR & TR & SF & SR & TR & SF & Avg. & SR & TR & SF & SR & TR & SF & Avg. \\
\midrule
\multicolumn{16}{l}{\textit{Previously reported}} \\
TSN~\cite{wang2016temporal} & Kinetics labels & -- & -- & -- & -- & -- & -- & -- & 36.5 & -- & -- & -- & 73.4 & -- & -- \\
ClipBERT~\cite{lei2021less} & image captions & -- & -- & -- & -- & -- & -- & -- & 30.8 & -- & -- & -- & 65.4 & -- & -- \\
S3D~\cite{miech2020milnce} & ASR & 39.9 & 87.4 & 20.1 & 45.3 & 87.8 & 21.7 & 50.37 & 37.5 & 68.5 & 19.9 & 37.3 & 70.2 & 28.1 & 43.58 \\
SlowFast~\cite{feichtenhofer2019slowfast} & Kinetics labels & 44.9 & 89.7 & 23.4 & 48.5 & 89.8 & 24.0 & 53.38 & 32.9 & 72.4 & 23.0 & 39.6 & 71.6 & 25.6 & 44.18 \\
VideoCLIP~\cite{xu2021videoclip} & ASR & 51.3 & 94.7 & 24.2 & 60.1 & 92.3 & 26.0 & 58.10 & 39.4 & 82.9 & 30.0 & 51.2 & 72.5 & 34.6 & 51.77 \\
TimeSformer~\cite{bertasius2021timesformer} & Kinetics labels & 55.5 & 95.0 & 25.9 & 60.9 & 93.8 & 27.1 & 59.70 & 48.3 & 87.0 & 32.7 & 54.6 & 88.9 & 38.2 & 58.28 \\
DistantSup.~\cite{lin2022distant} & ASR + steps & 58.4 & 96.1 & 28.3 & 64.2 & 95.2 & 29.7 & 61.98 & 54.1 & 88.2 & 35.5 & 57.0 & 90.0 & 39.4 & 60.70 \\
TaskGraph~\cite{ashutosh2023taskgraph} & ASR + steps + graph & 59.5 & 97.1 & 29.5 & 64.5 & 96.0 & 30.2 & 62.80 & 55.2 & 89.4 & 36.3 & 57.2 & 90.5 & 40.2 & 61.47 \\
\midrule
\multicolumn{16}{l}{\textit{DINOv3 backbone}} \\
DINOv3 (frozen) & -- & 52.5\std{.2} & 90.4\std{.5} & 26.2\std{.6} & 58.4\std{.3} & 91.4\std{.2} & 26.4\std{.6} & 57.53\std{.25} & 54.9\std{.2} & 89.5\std{.1} & 34.0\std{.0} & 55.7\std{.1} & 87.9\std{.1} & 33.3\std{.1} & 59.21\std{.02} \\
TaskGraph objective & ASR + steps + graph & \textbf{59.6}\std{.2} & \underline{93.9}\std{.2} & 27.1\std{.1} & \textbf{66.3}\std{.2} & \textbf{95.2}\std{.2} & 27.7\std{.6} & \textbf{61.63}\std{.16} & \underline{59.5}\std{.0} & \textbf{92.1}\std{.2} & \textbf{35.0}\std{.2} & \underline{60.9}\std{.2} & \underline{90.7}\std{.3} & \underline{34.3}\std{.4} & \underline{62.09}\std{.14} \\
\cmidrule(l{2pt}r{2pt}){1-16}
ORDER-CE & time & 58.1\std{.2} & 92.7\std{.2} & \underline{27.2}\std{.2} & 63.8\std{.5} & 93.9\std{.9} & 27.6\std{.2} & 60.56\std{.25} & 59.3\std{.3} & 91.0\std{.1} & 34.7\std{.1} & 60.2\std{.6} & 90.2\std{.2} & \textbf{34.4}\std{.2} & 61.62\std{.15} \\
ORDER-MSE & time & 56.7\std{.5} & 92.7\std{.6} & 26.7\std{.2} & 62.8\std{.4} & 94.4\std{.5} & 27.6\std{.7} & 60.13\std{.19} & 58.4\std{.3} & 90.3\std{.3} & 34.6\std{.2} & 59.7\std{.4} & 89.8\std{.0} & 33.7\std{.1} & 61.10\std{.10} \\
ORDER-Rank & time & \underline{58.6}\std{.5} & 93.6\std{.0} & \underline{27.2}\std{.3} & 64.3\std{.2} & 94.2\std{1.1} & \textbf{28.1}\std{.2} & 60.99\std{.10} & \underline{59.5}\std{.4} & \underline{91.2}\std{.2} & \underline{34.9}\std{.2} & 60.3\std{.3} & 90.5\std{.6} & 34.0\std{.4} & 61.74\std{.13} \\
\quad + captions & time + captions & \underline{58.6}\std{.2} & \textbf{94.1}\std{.4} & \textbf{27.6}\std{.3} & \underline{65.3}\std{.4} & \underline{94.6}\std{.6} & \underline{27.9}\std{.2} & \underline{61.35}\std{.11} & \textbf{60.2}\std{.2} & \textbf{92.1}\std{.1} & \underline{34.9}\std{.2} & \textbf{61.2}\std{.1} & \textbf{90.8}\std{.2} & \underline{34.3}\std{.1} & \textbf{62.26}\std{.08} \\
\bottomrule
\end{tabular}}
\end{table*}

\subsection{Comparison with Semantic Keystep Supervision}
\label{appendix:experiment_taskgraph}

\Cref{tab:appendix_downstream} reports the full recognition and forecasting results discussed in Sec.~\ref{sec:experiment_taskgraph} of the main paper.
TaskGraph~\cite{ashutosh2023taskgraph} supervises video representations with semantic keystep pseudo-labels, obtained by matching clip narrations to wikiHow step descriptions.
We post-train TaskGraph and \methodname{} from the same pretrained DINOv3 backbone, using the same source corpus and checkpoint selection criterion.
The two objectives therefore differ in the supervision (keystep semantics versus position in time) and in the windows they are applied to (narrated clips versus uniform windows). Each objective uses the windows it is defined on; the narrated clips are those for which TaskGraph's keystep labels exist, which may favor it.

\paragraph{Learning without keystep labels.}
All three \methodname{} variants improve every metric over frozen DINOv3, raising the average from 57.53 to 60.13--60.99 on CrossTask and from 59.21 to 61.10--61.74 on COIN.
The largest gains occur in keystep recognition, improving by 4.2--6.1 points on CrossTask and 3.5--4.6 on COIN across the MLP and Transformer heads. 
On CrossTask, task recognition improves by 2.3--3.2 points
and keystep forecasting by 0.5--1.7 points.
On COIN, the corresponding gains are 0.8--2.6 and 0.4--1.1
points, respectively.

Despite using no semantic keystep labels, the three variants come within 0.64--1.50 points of TaskGraph on CrossTask (61.63) and 0.35--0.99 points on COIN (62.09).
TaskGraph retains its largest advantage in CrossTask keystep recognition, where its supervision directly targets the step identities.
The differences are smaller on task recognition and forecasting.
On CrossTask, \methodname{}-CE and \methodname{}-Rank slightly surpass TaskGraph in forecasting with the MLP (27.2 vs.\ 27.1), while \methodname{}-Rank also leads with the Transformer (28.1 vs.\ 27.7).
These results suggest that relative time provides much of the benefit of semantic keystep supervision, although explicit step labels remain useful for recognition.

\paragraph{Adding caption distances.}
We further examine whether language supervision complements temporal supervision.
\methodname{}-Rank+captions uses the same uniform windows and ranking objective as \methodname{}-Rank, but adds the cosine distance between MiniLM~\cite{wang2020minilm} caption embeddings to the temporal distance, with a weight of $\lambda=5$.
This improves nine of the twelve metrics over \methodname{}-Rank, increasing the dataset averages by 0.36 points on CrossTask and 0.52 on COIN.
The largest improvements occur in recognition, including CrossTask keystep recognition with the Transformer (64.3 to 65.3) and COIN keystep recognition with the MLP (59.5 to 60.2) and Transformer (60.3 to 61.2).

With caption supervision, the average reaches 61.35 on CrossTask, only 0.28 points below TaskGraph, and 62.26 on COIN, exceeding TaskGraph by 0.17 points.
The combined objective also achieves the best or tied-best DINOv3 result on four of the six COIN metrics.
Thus, temporal supervision alone approaches the performance of semantic keystep targets, while adding caption information further narrows the gap without constructing a predefined keystep vocabulary or assigning semantic pseudo-labels.

\section{Additional Studies}
\label{appendix:additional_studies}

\subsection{Qualitative Results}
\label{appendix:qualitative}

\paragraph{Following a procedure in another execution.}
To illustrate how post-training changes cross-execution feature similarity, we examine nearest-neighbor retrieval between two executions A and B of the same task. 
We partition execution A into $K=8$ equal temporal bins, matching the temporal construction of \methodname{}, and use the time point at the center of each bin as a query. 
For each query, we retrieve the time point across the entire execution B with the highest cosine similarity using raw per-second encoder features (with the pooling head $g_\phi$ discarded, as in all downstream evaluations). 
If the features capture procedural progress, the retrieved timestamps in B follow the chronological order of the queries. 
We visualize this correspondence both through the retrieved frames and via correspondence diagrams in the top row, where one line per query connects its relative time in A (upper axis) to the relative time of the retrieved frame in B (lower axis): parallel lines indicate preserved chronological order, line crossings correspond to discordant pairs in Kendall's rank correlation $\tau$, and strongly slanted lines indicate queries matched to distant stages of B ($\tau = 1$ for identical order, $\tau \approx 0$ for no monotonic relation). 
For each backbone, we compare the pretrained encoder $f_{\theta_0}$ (Frozen) against the encoders post-trained with \methodname{}-CE, \methodname{}-MSE, and \methodname{}-Rank ($K=8$ bins).

\begin{figure*}[tbp]
\centering
\includegraphics[width=\linewidth]{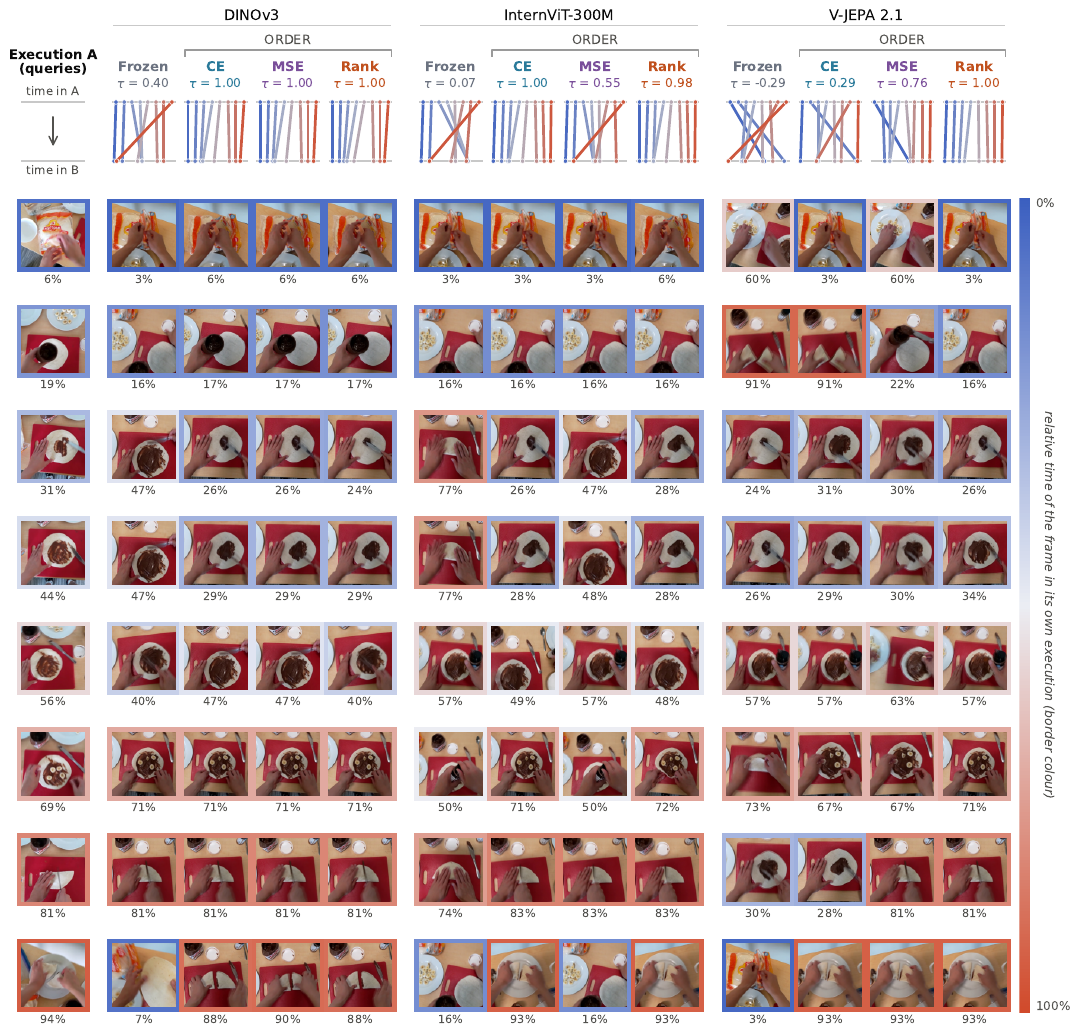}
\caption{\textbf{Following a procedure in another execution} (EgoPER, \emph{quesadilla}).
We split execution A into 8 equal segments and use the frame at the center of each segment as a query (left column).
For each encoder, the other columns show the frame of another execution B of the same recipe with the highest cosine similarity to each query.
Border color and percentage give each frame's relative time in its own execution, from blue (start) to red (end).
\textit{Top row:} each line joins a query's time in A (upper axis) to the time of its retrieved frame in B (lower axis); see the key on the left.
Parallel lines mean the retrieved frames follow the order of the queries, each crossing is a pair retrieved in the wrong order, and a long diagonal line is a query matched to a distant stage of B.
$\tau$ is Kendall's rank correlation between query and retrieved times.
Frozen is the pretrained encoder $f_{\theta_0}$; CE, MSE, and Rank are the encoders post-trained with \methodname{}-CE, \methodname{}-MSE, and \methodname{}-Rank ($K=8$ bins).
In this example, all three objectives make the retrieved moments follow the procedure more closely than the frozen encoder, raising $\tau$ for every backbone.}
\label{fig:supp_follow_recipe}
\end{figure*}

\paragraph{Qualitative Examples on EgoPER and COIN.}
\cref{fig:supp_follow_recipe} shows two executions of making a quesadilla from EgoPER. 
The frozen encoders frequently match queries to visually similar moments from distant stages of execution B, producing heavily slanted and crossing lines: for instance, DINOv3 matches the final serving query ($94\%$) to the opening of the tortilla package ($7\%$), while V-JEPA~2.1 retrieves the end of B ($91\%$) for early preparation and the beginning ($3\%$) for the final step. 
After post-training, all three variants of \methodname{} improve chronological alignment over the frozen encoder on every backbone, yielding nearly parallel correspondence lines that track the preparation from opening the package to spreading, adding banana slices, folding, and serving. 
Specifically, Kendall's $\tau$ increases from $0.40$ to $1.00$ across all three variants on DINOv3, from $0.07$ to $0.55$--$1.00$ on InternViT-300M, and from $-0.29$ to $0.29$--$1.00$ on V-JEPA~2.1.

\begin{figure*}[tbp]
\centering
\includegraphics[width=\linewidth]{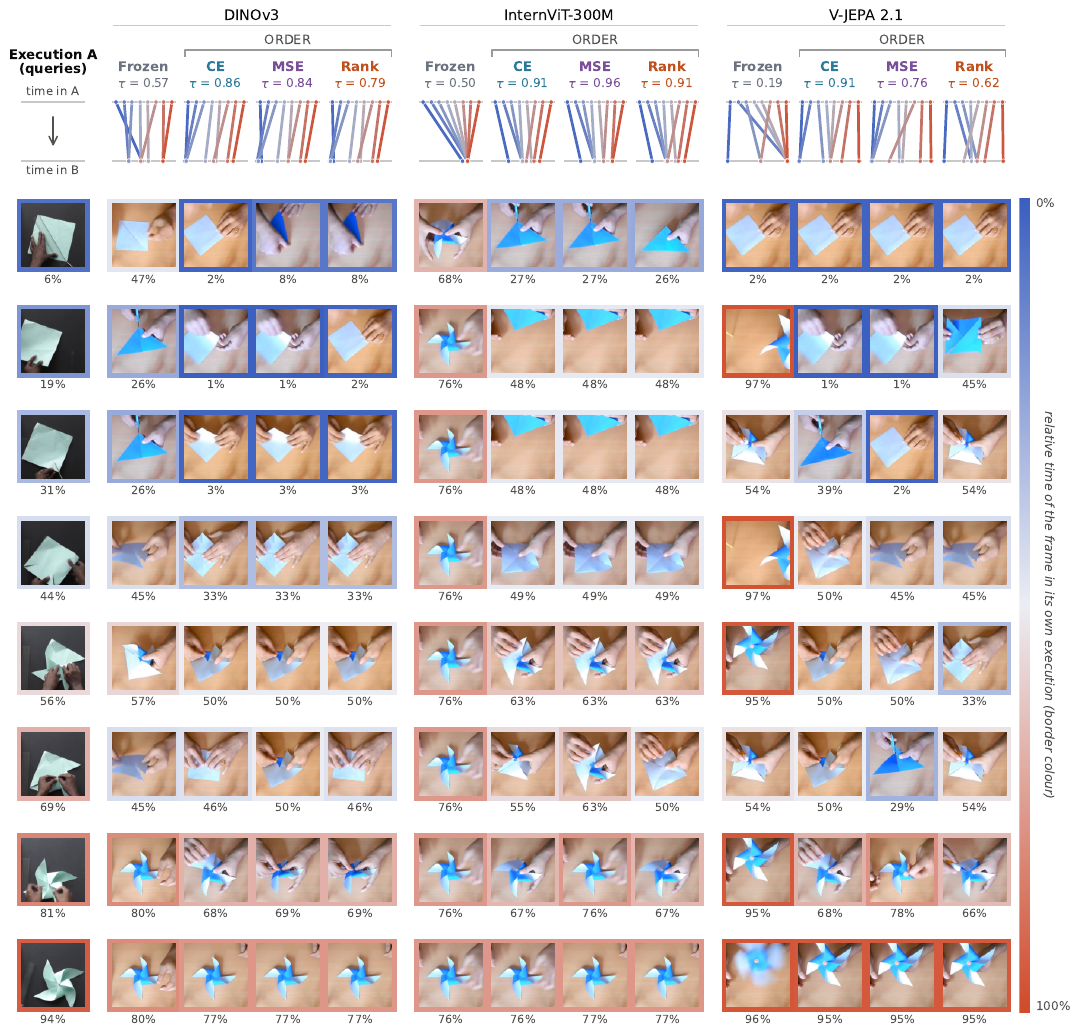}
\caption{\textbf{Following a procedure in another execution} (COIN, \emph{Make Paper Windmill}). 
Same construction as \cref{fig:supp_follow_recipe}.}
\label{fig:supp_follow_recipe_coin}
\end{figure*}

\cref{fig:supp_follow_recipe_coin} shows a more challenging example from COIN (\emph{Make Paper Windmill}), where successive folding stages can appear visually similar.
Frozen InternViT-300M matches seven of eight queries to the same moment of the other execution, while V-JEPA~2.1 frequently matches intermediate steps to its end.
Post-training produces more consistent correspondences, with Kendall's $\tau$ increasing from $0.57$ to $0.79$--$0.86$ on DINOv3, from $0.50$ to $0.91$--$0.96$ on InternViT-300M, and from $0.19$ to $0.62$--$0.91$ on V-JEPA~2.1.

\end{document}